\documentclass{article}

\usepackage[preprint]{neurips_2024}

\usepackage{booktabs}
\newcommand{\email}[1]{\href{mailto:#1}{\nolinkurl{#1}}}
\usepackage[utf8]{inputenc} %
\usepackage[T1]{fontenc}    %
\usepackage{hyperref}       %
\usepackage{url}            %
\usepackage{booktabs}       %
\usepackage{amsfonts}       %
\usepackage{nicefrac}       %
\usepackage{microtype}      %
\usepackage{xcolor}         %
\usepackage{lipsum}         %
\usepackage{CJKutf8}        %
\usepackage{graphicx}       %
\usepackage{amsmath}        %
\usepackage{xspace}         %
\usepackage{balance}        %
\usepackage{makecell}
\usepackage{bm}
\usepackage{subcaption}
\usepackage{fancyhdr}
\usepackage{multirow}
\usepackage{bigdelim}
\usepackage{longtable}
\usepackage{booktabs}  %
\usepackage{caption}   %
\usepackage{wrapfig}
\usepackage{multirow}
\usepackage{tabularx}
\title{YuLan-Hybrid: A MoE Language Model with \\Hybrid Linear and Sparse Attention}

\author{%
YuLan-Hybrid Team
}

\newcommand{\ie}{\emph{i.e.,}\xspace}

\newcommand{\eg}{\emph{e.g.,}\xspace}

\newcommand{\ignore}[1]{}

\usepackage{tcolorbox}
\definecolor{darkorange}{RGB}{255, 140, 0}
\definecolor{darkblue}{RGB}{84, 112, 198}
\definecolor{lightgreen}{RGB}{145, 204, 117}
\definecolor{lightyellow}{RGB}{250, 200, 88}
\definecolor{lightred}{RGB}{238, 102, 102}
\definecolor{lightblue}{RGB}{115, 192, 222}

\definecolor{darkred}{rgb}{0.55, 0.0, 0.0}
\definecolor{navy}{rgb}{0.0, 0.0, 0.55}
\definecolor{darkgreen}{rgb}{0.0, 0.39, 0.0}

\newtcolorbox{promptbox}[2][Prompt]{
  colback=black!5!white,
  arc=5pt, 
  boxrule=0.5pt,
  fonttitle=\bfseries,
  title=#1, 
  before upper={\scriptsize}, fontupper=\fontfamily{ptm}\selectfont,
  colframe=#2, %
}

\begin{document}

\maketitle

\thispagestyle{fancy}
\fancyhead{}
\lhead{\raisebox{-0.88cm}{\includegraphics[height=0.6cm]{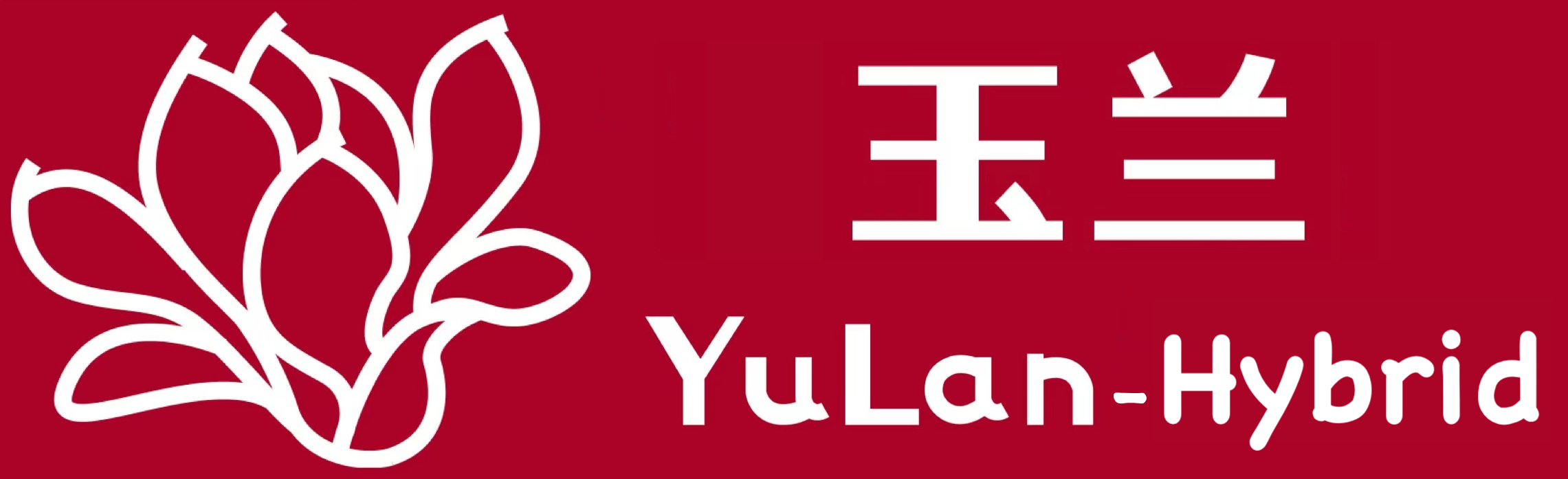}}\vspace{1mm}}

\begin{abstract}
Pre-training large language models (LLMs) remains computationally demanding, posing significant barriers to research groups with limited access to large-scale computing infrastructure. In this report, we present \textbf{YuLan-Hybrid}, a 34B-parameter Mixture-of-Experts (MoE) language model with 2B activated parameters per token, developed under constrained computational resources. YuLan-Hybrid integrates linear and sparse attention mechanisms to improve the computational efficiency of long-context modeling and supports context lengths of up to 512K tokens. To reduce computational costs, we progressively transform our previously developed 2.42B-parameter dense model, YuLan-Mini, into the target hybrid architecture through three major stages: linear attention conversion, MoE upcycling, and sparse attention conversion, involving approximately 1T additional training tokens in total. Throughout this process, despite severe computational constraints, we systematically explore architectural variants, data curation strategies, and training optimizations, while developing and optimizing our training infrastructure across both GPUs and NPUs. 
Extensive evaluations of both the base and instructed models show that YuLan-Hybrid is competitive on selected mathematical and coding benchmarks and achieves strong results on the evaluated agentic benchmarks. %
Related resources will be released at this link:
\url{https://github.com/RUCAIBox/YuLan-Hybrid}.

\end{abstract}

\begin{figure}[!h]
    \centering
    \includegraphics[width=0.98\linewidth]{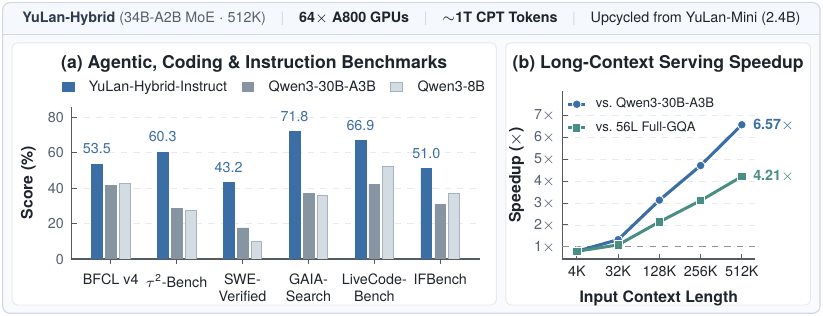}
    \caption{\textbf{Overview of YuLan-Hybrid under constrained laboratory resources.} Developed using 64 NVIDIA A800 GPUs, Hopper GPUs, and 16--32 Ascend NPUs, with $\sim$1T continual pre-training tokens by upcycling YuLan-Mini (2.4B dense) into a 34B-A2B hybrid linear/sparse-attention MoE supporting context lengths of up to 512K tokens. (a)~Instruction-tuned agentic, coding, and instruction-following performance compared with Qwen3 baselines. (b)~End-to-end long-context serving throughput speedup of the final YuLan-Hybrid model (49 GDN + 7 QSA layers) over Qwen3-30B-A3B-Instruct-2507 and an iso-architecture 56-layer full-GQA YuLan-MoE baseline (dummy weights) on four NVIDIA A800 GPUs (TP~4, BF16).}
    \label{fig:hero}
\end{figure}

\newpage
\setcounter{tocdepth}{3}  %
\tableofcontents
\newpage

\section{Introduction}
The pre-training of large language models (LLMs)~\citep{zhao_survey_2023} serves as the foundation for acquiring broad world knowledge, sophisticated reasoning capabilities, and fluent language understanding and generation from large-scale textual corpora. This paradigm has given rise to a diverse ecosystem of models, spanning proprietary systems such as OpenAI's GPT series~\citep{openai2023gpt4,openai2026gpt63astra} and Google's Gemini~\citep{geminiteam2023gemini,googledeepmind2026gemini4neon}, as well as open-weight models such as DeepSeek~\citep{deepseek-ai_deepseek_2024,deepseekai2026deepseekv41flash} and Qwen~\citep{yang2025qwen3technicalreport,qiu-arxiv-2026-Design}. These foundational models are increasingly shaping the landscape of AI research and applications, establishing LLMs as a central component of next-generation AI systems.

From a technical perspective, the LLM pre-training paradigm has undergone substantial evolution, moving beyond conventional dense Transformer architectures, exemplified by the original LLaMA models~\citep{touvron2023llama}, toward increasingly scalable and computationally efficient designs. In particular, Mixture-of-Experts (MoE) architectures have become increasingly prevalent, activating only a subset of model parameters for each token to reduce computational costs while maintaining large model capacity~\citep{shazeer2017moe,fedus2022switch}. Meanwhile, to accommodate increasingly long input sequences, linear and sparse attention mechanisms~\citep{child2019sparsetransformers,kimiteam2025kimilinearexpressiveefficient,deepseekai2026deepseekv4,qiu-arxiv-2026-Design} have emerged as important architectural advances, alleviating the quadratic computational complexity of full attention. Alongside these architectural developments, pre-training has continued to scale in both data volume and diversity, leveraging heterogeneous sources ranging from web-scale text and multilingual corpora to specialized domain-specific data, thereby enhancing model capabilities, generalization, and robustness.

However, LLM pre-training remains largely dominated by well-funded technology companies and large-scale research organizations. Their access to massive computational infrastructure, specialized engineering expertise, and carefully curated datasets creates substantial barriers to entry for the broader research community. Consequently, it has become increasingly uncommon for academic laboratories to independently pre-train and publicly release LLMs from scratch~\citep{biderman2023pythia,openlm2023openllama,du2024chinesetinyllmpretraining,zhang2024tinyllama,bolton2024biomedlm27bparameterlanguage,hu2025yulanmini,luo2026puro}. Such efforts remain concentrated in industry, largely due to the substantial computational costs and extensive engineering expertise required to conduct large-scale pre-training. This imbalance also limits research opportunities for early-career researchers: many PhD students working on LLMs have little or no opportunity to participate in full-scale pre-training before graduation, as access to industrial-scale infrastructure and relevant internship opportunities remains highly limited.

In this work, we investigate the feasibility of LLM pre-training under constrained research-laboratory conditions. Rather than focusing on conventional dense architectures, we study computationally efficient Mixture-of-Experts (MoE) Transformers equipped with efficient attention mechanisms, including linear and sparse attention. Although these architectural designs substantially reduce the computational costs of long-context modeling, they also introduce additional challenges in architectural conversion, training stability, and optimization, making it considerably more difficult to train effective LLMs from scratch. Accordingly, we examine these practical challenges of pre-training under limited computational resources and the engineering techniques required to make these computationally efficient yet architecturally complex models work effectively.

To this end, we aim to develop a reasonably capable language model under resource constraints through technical optimization and hands-on engineering, while systematically learning and mastering LLM training strategies, system-level engineering, and optimization techniques. This objective has motivated our development of the YuLan family of models, including YuLan-Chat~\citep{zhu_yulan_2024} and YuLan-Mini~\citep{hu2025yulanmini}. 
Our model adopts a hybrid MoE architecture that integrates linear and sparse attention, reducing reliance on conventional full-attention mechanisms to improve computational efficiency, particularly for long-context modeling. Given our limited computational budget, we build upon our previous work, YuLan-Mini~\citep{hu2025yulanmini}, a 2.42B-parameter dense language model that was also pre-trained from scratch by our team on 1T tokens. Reusing YuLan-Mini as the initialization backbone allows us to substantially reduce the computational costs associated with developing the new architecture\footnote{Despite the fact that starting from YuLan-Mini is not optimal for performance, our primary aim is to conduct the complete pre-training procedure ourselves, so that the performance gains can be more clearly attributed to our team's efforts.}.

Specifically, we progressively transform YuLan-Mini into the target hybrid architecture through three major transformation stages: first, replacing selected attention layers with Gated DeltaNet (GDN) layers~\citep{yang2025gateddelta}; second, upcycling the resulting model into a Mixture-of-Experts (MoE) architecture~\citep{komatsuzaki2023sparseupcycling}; and finally, converting the remaining attention layers into Qwen Sparse Attention (QSA)~\citep{qiu-arxiv-2026-Design}. %
Due to the constrained computational budget, we allocate approximately 1T training tokens to a progressive pre-training curriculum that gradually develops the model's capabilities, from general language understanding to agentic tasks. During pre-training, we progressively extend the context length from the original 4K to 512K tokens, enabling efficient modeling of substantially longer sequences. 

Following the pre-training process described above, we obtain \textbf{YuLan-Hybrid}, the final base model, a Mixture-of-Experts (MoE) model with 34B total parameters and 2B activated parameters per token (34B-A2B). It integrates linear and sparse attention mechanisms and supports a context length of up to 512K tokens. We further perform a lightweight post-training stage to obtain the corresponding instructed model. 
To evaluate YuLan-Hybrid, we conduct extensive experiments on both the base and instructed models across a diverse set of benchmarks. The results show that YuLan-Hybrid is competitive on selected mathematical and coding benchmarks and achieves strong results on the evaluated agentic benchmarks. In particular, YuLan-Hybrid demonstrates relatively strong performance on mathematical reasoning tasks (\eg AIME) and moderately challenging agentic benchmarks (\eg SWE-Bench-Verified and GAIA), while on Terminal-Bench its absolute score remains low, although it exceeds the selected baselines.

In terms of available computational resources, our pre-training was primarily conducted on 64 NVIDIA A800 GPUs and 16--32 Ascend NPUs, with Hopper GPUs used for architecture conversion and the 32K CPT stage.\footnote{We acknowledge that we received intermittent additional computational support from several sponsors during certain phases of the project. Nevertheless, the core experiments and the majority of our training runs were conducted within this limited computational allocation.} While this computational budget may be sufficient for many other research tasks, it remains highly constrained for pre-training LLMs from scratch, especially for those with complex hybrid architectures.
Within this limited compute budget, our team has made extensive efforts to explore architectural variants, optimize the training infrastructure, curate training data, and improve training strategies. This technical report documents these efforts and the practical experiences gained throughout the process. 

\section{Pre-training}
In this section, we elaborate on the overall pre-training process, covering model architecture, data, training strategies, and infrastructure. In what follows, we first provide an overview of YuLan-Hybrid and then describe each component of its development in detail.

\subsection{Overview}
\subsubsection{Model Architecture} 
YuLan-Hybrid is a sparse Mixture-of-Experts (MoE) language model pre-trained from our previously released dense model, YuLan-Mini. As summarized in Table~\ref{tab:model_config}, YuLan-Hybrid substantially expands the total parameter count through sparse activation. Specifically, YuLan-Mini~\citep{hu2025yulanmini} is a 2.4B-parameter dense model with a hidden size of 1,920 and a vocabulary of 99,000 tokens. It adopts a standard Transformer architecture with dense feed-forward networks (FFNs) and full attention as its token-mixing mechanism. Building on this foundation, YuLan-Hybrid expands the model to 34B total parameters, with approximately 2B parameters activated per token (denoted as 34B-A2B). In its 54 MoE layers (keeping the first two layers dense), it adopts a fine-grained sparse activation strategy, routing each token to 4 out of 192 routed experts alongside 1 shared expert that is always activated (5 activated experts per token in total). 
Its hidden size is slightly increased to 2,048, while the vocabulary remains unchanged.

\begin{figure}[t]
    \centering
    \includegraphics[width=\linewidth]{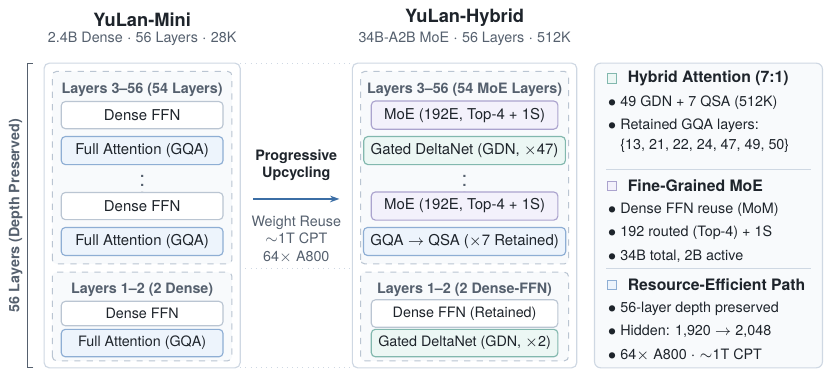}
    \caption{Layer-aligned architectural transformation from YuLan-Mini (2.4B dense, 56 layers) to YuLan-Hybrid (34B-A2B MoE, 56 layers). The first two layers retain dense FFNs while layers 3--56 are upcycled into fine-grained MoE layers (192 routed experts with top-4 routing plus 1 shared expert), paired with 49 GDN linear-attention layers and 7 non-uniformly retained GQA layers later converted to QSA.  }
    \label{fig:arch-transform}
\end{figure}

The architectural extensions of YuLan-Hybrid involve two main changes (Figure~\ref{fig:arch-transform}). First, we replace the dense FFNs with an MoE structure, substantially increasing model capacity through sparse activation while maintaining computational efficiency. Second, we introduce a hybrid attention mechanism that replaces standard full attention with Gated Delta Networks (GDN)~\citep{yang2025gateddelta} and Qwen Sparse Attention (QSA)~\citep{qiu-arxiv-2026-Design}. This design improves the efficiency of long-context modeling while aiming to retain the capabilities of attention-based mechanisms. Specifically, YuLan-Hybrid reduces its reliance on full attention by incorporating 49 GDN layers and 7 QSA layers, enabling it to efficiently support context lengths of up to 512K tokens. Considering the incorporation of GDN layers, we adopt a NoPE design, since GDN can implicitly encode positional information; for the QSA layers, we apply DroPE~\citep{gelberg2025drope} to the attention mechanism and partial RoPE to the sparse block indexer~\citep{qiu-arxiv-2026-Design}.

\begin{table}[t]
\centering
\caption{Comparison between YuLan-Mini and YuLan-Hybrid.}
\label{tab:model_config}
\begin{tabular}{lcc}
\toprule
 & \textbf{YuLan-Mini} & \textbf{YuLan-Hybrid} \\
\midrule
Model Size    & 2.4B  & 34B-A2B \\
Layer Number & 56 & 56\\
Hidden Size   & 1920  & 2048 \\
Vocab Size    & 99,000 & 99,000 \\
Channel Mixer & Dense & MoE \\
Time Mixer    & GQA  & QSA+GDN \\
Position Encoding & RoPE & NoPE\\
\bottomrule
\end{tabular}
\end{table}

\begin{figure}[t]
    \centering
    \includegraphics[width=\linewidth]{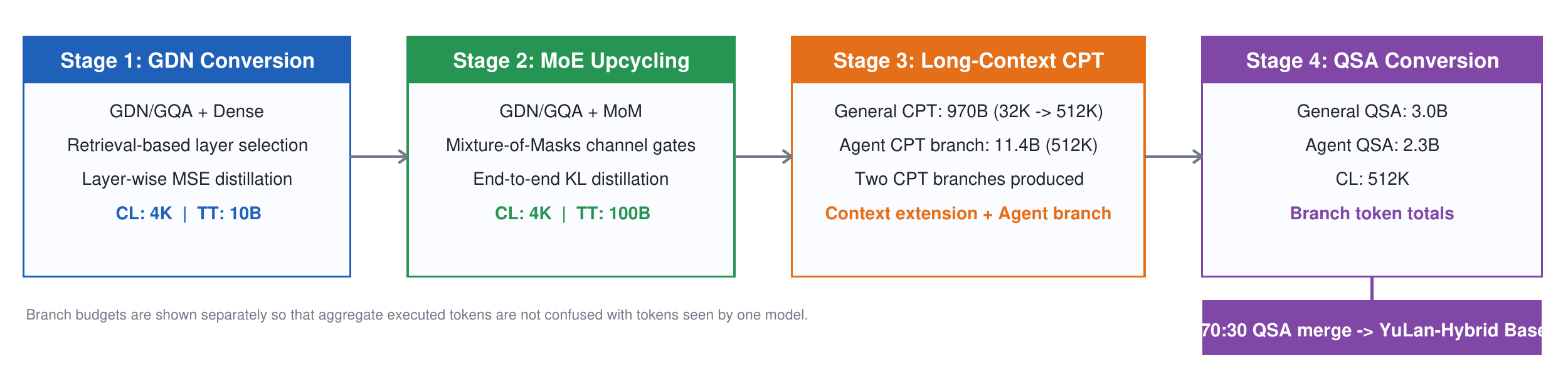}
    \caption{Full training pipeline of progressive architecture conversion followed by long-context continual pre-training and sparse attention conversion.}
    \label{fig:pipeline}
\end{figure}

\subsubsection{Pre-training Process}
We adopt YuLan-Mini (Stage 25) as the initialization backbone and develop a progressive pre-training pipeline that integrates architectural upcycling with continual pre-training (CPT). Starting from the original dense architecture, we progressively evolve the model into a hybrid architecture combining linear and sparse attention, while simultaneously extending its context length through successive stages of pre-training. 
As illustrated in Figure~\ref{fig:pipeline}, the overall pipeline consists of four major training stages and involves approximately 1T training tokens.

\paragraph{Stage 1: GDN Conversion (CL: 4K, TT: 10B)} We first introduce GDN into the dense YuLan-Mini architecture by selectively replacing GQA attention layers with GDN modules. Here, \emph{CL} denotes the context length, and \emph{TT} denotes the number of training tokens. To facilitate this architectural transformation while preserving the model's existing capabilities, we employ layer-wise distillation on approximately 10B tokens, where each newly introduced GDN layer is trained to match the output behavior of its corresponding original attention layer~\citep{goldstein-arxiv-2025-RADLADS}. The distilled layers are then assembled into a 7:1 GDN-to-attention hybrid model guided by retrieval importance. This process enables the model to progressively adapt to the new attention architecture.

\paragraph{Stage 2: MoE Upcycling (CL: 4K, TT: 100B)}  Building upon the GDN-integrated architecture, we further convert the dense feed-forward networks (FFNs) into a MoE architecture. To facilitate this conversion, we adopt a Mixture-of-Masks (MoM) mechanism~\citep{liu-proc-2025-Masks}, in which learnable channel masks over the inherited FFN capture expert specialization. These masks determine how the original FFN channels are assigned to different experts, allowing the dense parameters to be reorganized into a sparse expert structure. Once the channel assignments are learned, we materialize them into separate expert weights to construct the MoE modules.  
Following the structural conversion, we perform end-to-end distillation on 100B tokens using KL divergence, with the original dense YuLan-Mini serving as the teacher. This distillation step aims to recover potential performance degradation caused by architectural changes and preserve the knowledge encoded in the original model. 

\paragraph{Stage 3: Long-Context Training (CL: 32K $\rightarrow$ 512K, TT: 981B)}  After completing the GDN-MoE conversion, we conduct large-scale continual pre-training to expand the model's context length, and further incorporate agentic training and model fusion to further enhance the model's capabilities in complex interactions and multi-step tasks. This stage uses approximately 981B tokens and follows a three-stage context-extension curriculum. This stage establishes the long-context architecture and substantially expands its general and agentic capabilities.

\paragraph{Stage 4: QSA Conversion (CL: 512K, TT: 5.3B)} To further improve attention efficiency, we subsequently convert the remaining seven GQA layers into QSA layers. This stage consists of KL distillation and sparse training, using approximately 2B and 3.3B tokens, respectively, aggregated across the two QSA branches. The conversion introduces sparse attention into the remaining attention layers, further improving the efficiency of processing extended contexts while building upon the capabilities acquired in the preceding stages. This final training phase consolidates the architectural and capability improvements accumulated throughout the pre-training pipeline, yielding the final YuLan-Hybrid model. 

In what follows, we discuss the training details of architecture conversion (Stages 1, 2, and 4), the pre-training data, and the pre-training recipe in Sections~\ref{sec:architecture-transformation}, \ref{sec:pretraining-data}, and \ref{sec:pre-training-recipe}, respectively.

\subsection{Architecture Transformation}
\label{sec:architecture-transformation}
In this section, we present the three major transformation stages involved in developing the architecture of YuLan-Hybrid. 

\subsubsection{GDN Conversion}

\begin{figure}[t]
    \centering
    \includegraphics[width=\linewidth]{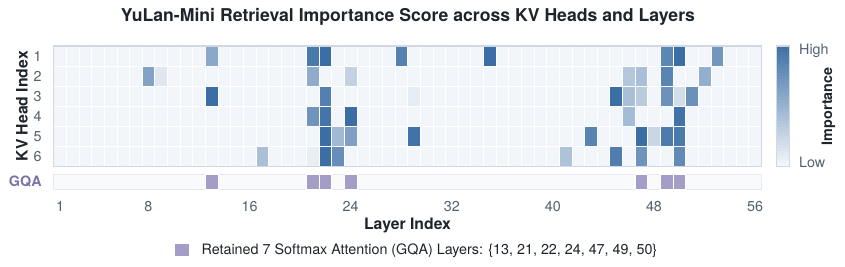}
    \caption{Retrieval importance scores across the six KV head groups and 56 layers of YuLan-Mini. Darker blue indicates stronger reliance on full-context attention; the bottom bar marks the seven non-uniformly retained GQA layers (\{13, 21, 22, 24, 47, 49, 50\}).}
    \label{fig:layer-selection}
\end{figure}

\paragraph{Gated Delta Networks~(GDN)} GDN is a recently proposed efficient sequence modeling mechanism that generalizes linear attention and delta-based recurrent networks~\citep{yang2025gateddelta}. Its core recurrence is defined as:
\begin{gather}
\mathbf S_t = \alpha_t\left(\mathbf I-\beta_t\bm k_t\bm k_t^\top\right)\mathbf S_{t-1} + \beta_t\bm k_t\bm v_t^\top,
\end{gather}
where $\mathbf S_t$ is a memory matrix, $\bm k_t$ and $\bm v_t$ are key and value vectors, and $\alpha_t, \beta_t$ are learnable gates that control memory retention and update.
Compared to full attention, GDN offers two key benefits: (1) linear complexity in sequence length, enabling efficient long-context processing, and (2) dynamic gating that adaptively retains or discards historical information. In our hybrid design, GDN layers efficiently integrate context into compressed recurrent states, while the retained attention layers preserve precise content-based retrieval.

\paragraph{Attention Layer Selection} %
Since we aim to convert some attention layers into more efficient GDN layers, we must  determine which softmax attention layers to retain and at what GDN sparsity ratio.

\begin{table}[t]
  \centering
  \caption{Comparison of uniform interleaving and retrieval-importance-based
  non-uniform selection after layer-wise distillation. Both configurations
  retain seven softmax attention layers (7:1 ratio).}
  \label{tab:attention_layer_selection}
  \small
  \setlength{\tabcolsep}{6.5pt}
  \renewcommand{\arraystretch}{1.15}
  \begin{tabular}{lcccccc}
    \toprule
    Selection & GSM8K & MATH & BBH & RULER-4K & RULER-8K & RULER-16K \\
    \midrule
    Uniform     & 15.69 & 10.10 & 12.64 & 6.14 & 4.99 & 5.56 \\
    Non-uniform & \textbf{35.10} & \textbf{15.58} & \textbf{29.11} & \textbf{65.51} & \textbf{58.69} & \textbf{34.33} \\
    \bottomrule
  \end{tabular}
\end{table}

$\bullet$ \emph{Retrieval Importance based Selection}. Uniform interleaving of attention and GDN layers in proportion is commonly adopted in hybrid models trained from scratch, but may be suboptimal when converting a pretrained full-attention model, because individual attention layers vary in their importance for long-context recall. Inspired by DuoAttention~\citep{xiao-arxiv-2024-DuoAttention}, we estimate the retrieval importance of each GQA head group by measuring the discrepancy between the model outputs obtained when that group uses full attention and when it uses StreamingLLM-style attention~\citep{xiao2024streamingllm}. A larger discrepancy indicates greater reliance on full-context retrieval. We average these scores within each layer to obtain layer-level importance scores and, based on this ranking, heuristically select seven layers to retain softmax attention (Figure~\ref{fig:layer-selection}). As shown in Table~\ref{tab:attention_layer_selection}, the resulting non-uniform configuration consistently outperforms uniform interleaving across all six benchmarks at the same GDN replacement ratio. 

$\bullet$ \emph{GDN Selection Ratio}.   Another key design choice in our hybrid architecture is the ratio of GDN layers to standard softmax attention layers, which we refer to as the GDN sparsity ratio. We compare two non-uniform configurations: 3:1 (one softmax attention layer for every three GDN layers) and a more aggressive 7:1 ratio. Because replacing more attention layers introduces a larger initial discrepancy prior to full-model adaptation, we evaluate this ratio trade-off after a 20B-token standalone dense end-to-end KL distillation run. As shown in Table~\ref{tab:gdn_ablation}, once distillation is adapted end to end, the 7:1 configuration closely matches 3:1 across downstream benchmarks while halving the number of full-attention layers and their long-context KV-cache footprint. This higher GDN ratio also reduces inference cost at long context lengths, where GDN layers are inherently more efficient than full softmax attention in both prefilling and decoding. Based on these findings, we adopt the 7:1 ratio as the default configuration for YuLan-Hybrid.

\begin{table}[t]
  \centering
  \caption{Comparison of 3:1 and 7:1 GDN-to-attention ratios after end-to-end
  KL distillation (20B tokens). Both configurations use
  retrieval-importance-based non-uniform selection.}
  \label{tab:gdn_ablation}
  \small
  \setlength{\tabcolsep}{7pt}
  \renewcommand{\arraystretch}{1.15}
  \begin{tabular}{lccccc}
    \toprule
    Ratio (GDN:Attn) & GSM8K & MATH & EvalPlus & BBH & RULER-4K \\
    \midrule
    3:1 (42:14) & 63.99 & 38.64 & 54.58 & 38.35 & 77.81 \\
    7:1 (49:7)  & 63.99 & 38.02 & 52.98 & 36.48 & 74.29 \\
    \bottomrule
  \end{tabular}
\end{table}

\paragraph{Training Details} In this part, we describe the detailed training process that converts attention layers into GDN layers while preserving the original performance as much as possible.

$\bullet$ \emph{Layer-wise Distillation}.  Following prior work~\citep{goldstein-arxiv-2025-RADLADS,li-arxiv-2025-Distilling}, we initialize the newly introduced GDN modules by layer-wise distillation.
For parameter initialization, the QKV projections are randomly initialized, the $\texttt{conv1d}$ weights follow PyTorch's default scheme, $\texttt{dt\_bias}$ is set to one, and $\texttt{A\_log}$ is set to $\log A$ with $A \sim \mathcal{U}(1, 16)$.
For each converted layer, the input to the original softmax attention layer in the teacher is fed to both the teacher attention module and its corresponding GDN module, and we minimize the mean squared error loss between their outputs. 
Only the newly introduced GDN modules are optimized at this stage, while the remaining model parameters are kept frozen. 
This module-level objective provides a stable initialization for the GDN layers before they are adapted within the full hybrid model.

$\bullet$ \emph{End-to-End Distillation}. Following layer-wise distillation, we replace the full-attention layers selected for conversion with their corresponding distilled GDN modules, and perform end-to-end distillation to adapt the resulting hybrid model. We use YuLan-Mini as the teacher and optimize all parameters of the hybrid student by minimizing the KL divergence between their next-token distributions. In practice, we merge this stage with the KL-divergence distillation during MoE upcycling (Section~\ref{sec:moe}) and jointly distill the GDN–MoM student, performing model-level GDN adaptation and expert-mask learning within a single training stage.

$\bullet$ \emph{Data Scaling}.  We  conduct ablation studies to investigate the impact of training token budget. We scale the distillation data from 1B to 10B tokens and observe a consistent improvement in the downstream performance of the converted model. This indicates that the layer-wise distillation process benefits from larger amounts of training data, and the quality of the converted GDN layers continues to improve without saturating within this range.

$\bullet$ \emph{Learning Rate Schedule}.  Regarding the learning rate schedule, we compare two strategies: cosine annealing and a constant learning rate. We find that cosine annealing does not bring additional gains over the simpler warmup-stable schedule during the distillation process. 
Maintaining a constant learning rate after warmup provides more consistent gradient updates for the newly initialized GDN layers to converge, whereas annealing prematurely reduces the learning rate before the GDN modules are fully adapted. 
Therefore, we adopt the warmup-stable schedule as the default configuration for all distillation experiments. 

\subsubsection{MoE Upcycling with Mixture-of-Masks}
\label{sec:moe}
After GDN conversion on selected attention layers, we perform MoE upcycling on the dense FFNs using an efficient Mixture-of-Masks approach~\citep{liu-proc-2025-Masks}. The MoM approach reduces training-time expert-parameter memory during mask-based distillation by sharing the inherited dense FFN weights; after export, the model stores independently parameterized experts.

\begin{figure}[t]
    \centering
    \includegraphics[width=0.84\linewidth]{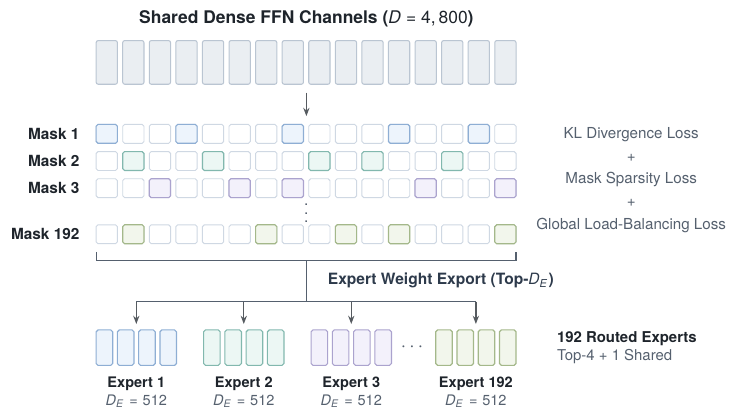}
    \caption{Illustration of our fine-grained MoE upcycling pipeline using Mixture-of-Masks (MoM)~\citep{liu-proc-2025-Masks}. Virtual experts share the inherited dense FFN parameters during distillation while learning overlapping channel masks, and are then exported into 192 independent routed experts (width $D_E=512$, Top-4 activated) plus one shared expert.}
    \label{fig:mom-upcycling}
\end{figure}

\paragraph{Masked Intermediate Activations as Experts}
The main idea of the MoM approach is to instantiate experts by applying different mask vectors to the original activations, thereby reducing the cost of explicitly maintaining individual experts during the MoE instantiation process. Unlike conventional MoE upcycling methods that directly partition the intermediate dimension of FFNs into experts, MoM defines a set of mask vectors, allowing us to simulate virtual experts by applying these masks to the intermediate activations.
During MoM upcycling, we consider the unclamped SwiGLU FFN in YuLan-Mini, which computes the activation of the input representation $\bm{x}\in\mathbb{R}^{d}$ for a token as follows: 
\begin{align}
  \bm{h}(\bm{x})
  &= \operatorname{SiLU}(\mathbf{W}_G\bm{x})
     \odot (\mathbf{W}_U\bm{x}),
  \label{eq:ffn-hidden}\\
  \operatorname{FFN}(\bm{x})
  &= \mathbf{W}_D\bm{h}(\bm{x}),
  \label{eq:ffn-output}
\end{align}
where $\mathbf{W}_G,\mathbf{W}_U\in\mathbb{R}^{D\times d}$ and
$\mathbf{W}_D\in\mathbb{R}^{d\times D}$, and ``$\odot$'' denotes element-wise
multiplication. 
In MoM, it is built on these matrices of the dense FFN and applies a token-dependent mask $\bar{\bm{m}}(\bm{x})$ to construct the expert output. 
For each token, the router
selects a top-$k$ set $\mathcal{T}(\bm{x})$ of experts. Let $q_i(\bm{x})$ denote the routing weight assigned to expert $i\in\mathcal{T}(\bm{x})$, normalized over the selected experts.
Instead of directly using $q_i(\bm{x})$, we apply square-root gating, $p_i(\bm{x})=\sqrt{q_i(\bm{x})}$, which satisfies $\sum_{i\in\mathcal{T}_k(\bm{x})}p_i(\bm{x})^2=1$. Formally, the merged mask and the MoM output are then given as follows:
\begin{align}
  \bar{\bm{m}}(\bm{x})
  &= \sum_{i\in\mathcal{T}_k(\bm{x})}
     p_i(\bm{x})\bm{m}_i
     + g_s(\bm{x})\bm{m}_S,
  \label{eq:mom-merged-mask}\\
  \operatorname{MoM}(\bm{x})
  &= \mathbf{W}_D\!\left(
     \bm{h}(\bm{x})\odot\bar{\bm{m}}(\bm{x})
     \right),
  \label{eq:mom-forward}
\end{align}
where $\bm{m}_i,\bm{m}_S\in[0,1]^D$ are continuous mask values during hard-concrete training and $g_s(\bm{x})$ is the sigmoid gate for the shared expert. Binary $\{0,1\}$ values correspond to saturated or discretized masks.
To make the discrete channel selection trainable, we parameterize every mask entry with a hard-concrete gate~\citep{louizos2018learning}, which relaxes a binary mask into a differentiable variable on $[0,1]$ with probability mass concentrated at both endpoints; the masks therefore recover exact $0/1$ selection once the gates saturate.
The routed and shared contributions can then be combined directly in mask space, allowing us to apply $\mathbf{W}_D$ only once rather than separately for each virtual expert.

\paragraph{Mask Initialization and Sparsification} 
For each converted layer, the inherited FFN weights are shared across $N=192$ routed mask vectors and one shared-expert mask vector.
The inherited FFN has an intermediate width of $D=4800$, whereas each target expert has a width of $D_E=512$. We apply the MoM mechanism to the remaining 54 layers, while keeping the first two Transformer layers as dense FFNs. {To learn a subset of $D_E$ channels for each ``virtual'' expert, we parameterize every entry of the mask vector with a hard-concrete gate}, which provides a differentiable relaxation of binary channel selection during distillation. To ensure a high-quality initial assignment across experts, we employ the gate projection $\mathbf{W}_G$ of the FFN component and select the $N$ most dissimilar dimensions as the initial saliency dimensions, each representing an expert. For each saliency dimension, we assign higher initial activation probabilities to the $D_E$ most similar channels, thereby deriving the corresponding expert. Empirical ablations suggest that this initialization method is more stable than random mask initialization.
Note this grouping is used only for initialization; all gate parameters remain trainable. 
Let $\pi_{ij}=\Pr(m_{ij}>0)$ denote the probability that channel $j$ is active in routed mask $i$, and define $\pi_{\mathrm S,j}$ analogously for the shared mask. The width errors are
\begin{equation}
\delta_i=\frac{\sum_{j=1}^{D}\pi_{ij}-D_E}{D},\qquad
\delta_{\mathrm S}=\frac{\sum_{j=1}^{D}\pi_{\mathrm S,j}-D_E}{D}.
\end{equation}
We apply the same normalized width penalty to the routed and shared masks:
\begin{equation}
\mathcal{L}_{\mathrm{mask}}
=\frac{1}{N+1}\left[
\sum_{i=1}^{N}\left(|\delta_i|+\delta_i^2\right)
+\left(|\delta_{\mathrm S}|+\delta_{\mathrm S}^2\right)
\right].
\label{eq:mom-sparsity}
\end{equation}
This objective combines an absolute term with a quadratic term that places greater weight on large deviations.

\paragraph{Training Objective and Optimization} The training objective combines KL distillation, mask sparsity, and global load balancing~\citep{qiu-arxiv-2025-Demons}:
\begin{equation}
\mathcal{L}_{\mathrm{MoM}}
=\alpha_{\mathrm{KL}}\mathcal{L}_{\mathrm{KL}}
+\lambda_{\mathrm{mask}}\mathcal{L}_{\mathrm{mask}}
+\lambda_{\mathrm{LB}}\mathcal{L}_{\mathrm{LB}},
\end{equation}
where $\mathcal{L}_{\mathrm{KL}}$ is the distillation loss and $\mathcal{L}_{\mathrm{LB}}$ is the global MoE load-balancing loss. We use $\alpha_{\mathrm{KL}}=0.5$ and $\lambda_{\mathrm{mask}}=\lambda_{\mathrm{LB}}=0.1$.
In preliminary experiments, we find that effective mask sparsification requires careful tuning of both the sparsity regularization strength and the mask learning rate: overly weak regularization can result in more than $D_E$ active channels per mask, whereas an excessively large mask learning rate can destabilize training.
After replacing the FFN modules with MoM, we obtain a hybrid model consisting of  GDN and MoM modules. We treat this hybrid model as the student and use the initial checkpoint as the teacher for KL divergence distillation. We used a total of 100B tokens in this stage. 
We find that the data mixture used for KL divergence distillation is critical for model recovery. Specifically, the training corpus comprises 40\% of the teacher model's original pre-training data together with 60\% newly introduced training data. During KL divergence distillation, we find that it is also important to unfreeze all parameters of the student model; otherwise, performance is significantly affected. Another interesting finding is that this training stage should build on the checkpoint before learning rate annealing. We find that models obtained through layer-wise distillation with KL divergence, starting from the pre-annealing checkpoint, consistently outperform those initialized from the post-annealing checkpoint.

\paragraph{MoE Construction}
After distillation, we instantiate each learned virtual expert as an independently parameterized expert in an MoE layer that retains the square-root-gated routing convention. For each routed expert, let $\bm{s}_i\in\mathbb{R}^{D}$ denote the deterministic gate values obtained by evaluating the hard-concrete gates of its learned mask vector $\bm m_i$, and let $\mathcal{I}_i=\operatorname{TopIdx}_{D_E}(\bm{s}_i)$ denote the indices of the $D_E$ largest entries. Because $\bm{m}_i$ scales the intermediate activation immediately before the down projection in Eq.~\ref{eq:mom-forward}, the weights of exported expert $i$ are given as: 
\begin{equation}
  \mathbf{W}_G^{(i)}=\mathbf{W}_G[\mathcal{I}_i,:],\qquad
  \mathbf{W}_U^{(i)}=\mathbf{W}_U[\mathcal{I}_i,:],\qquad
  \mathbf{W}_D^{(i)}=\mathbf{W}_D[:,\mathcal{I}_i]\operatorname{Diag}\!\bigl(\bm{s}_i[\mathcal{I}_i]\bigr).
  \label{eq:mom-export-weights}
\end{equation}
The retained gate values are folded into $\bm{W}_D^{(i)}$, so the exported model no longer requires the mask bank. The shared expert is materialized in the same manner, while all other model parameters are copied unchanged, yielding a standard MoE checkpoint for continual pre-training.

For completeness, the exported MoE output is
\begin{equation}
\operatorname{MoE}(\bm{x})=\sum_{i\in\mathcal{T}_k(\bm{x})}p_i(\bm{x})E_i(\bm{x})+g_s(\bm{x})E_{\mathrm S}(\bm{x}),
\end{equation}
where $E_i$ and $E_{\mathrm S}$ denote the exported routed and shared experts, respectively, and $p_i$ and $g_s$ follow the square-root-gated routing convention defined above.

\subsubsection{Sparse Attention Conversion}
\label{sec:qsa}
After GDN conversion and MoE upcycling, we perform continual pre-training and progressively extend the context length to 512K tokens. Although GDN reduces the computational cost of sequence modeling, the remaining full attention layers still have quadratic computational complexity with respect to the sequence length.
To further improve long-context efficiency, we convert the remaining GQA layers to QSA layers~\citep{qiu-arxiv-2026-Design}. QSA retains the GQA structure
and uses a lightweight indexer to select relevant blocks for attention computation. Compared with token-level selection, block-level selection further reduces the computational cost of the indexer. The conversion process consists of two major steps: KL distillation and sparse training, which are detailed below. 

\paragraph{Block Selection}
To reduce the cost of block selection, we introduce a lightweight indexer in each GQA layer to estimate the importance of each block for each query. The resulting importance scores are used to select blocks for sparse attention.
The indexer adopts a multi-query attention (MQA) structure with 4 query heads and 1 shared key head, each with a head dimension
of $d_{\mathrm{I}}=128$. Given the normalized hidden state $\bm{x}_i$ at position $i$, the indexer query and key are computed as
\begin{equation}
  \bm{q}_i^h =
  \operatorname{RoPE}\left(
    \operatorname{RMSNorm}(\mathbf{W}_Q^h\bm{x}_i), i
  \right),
  \quad
  \widetilde{\bm{k}}_i = \mathbf{W}_K\bm{x}_i,
\end{equation}
where $\mathbf{W}_Q^h$ and $\mathbf{W}_K$ are the query and key projection matrices. We partition the sequence into non-overlapping blocks of $r=4$ consecutive tokens.
Denoting the starting position of block $j$ by $p_j$, the compressed key is computed as
\begin{equation}
  \bm{k}_j =
  \operatorname{RoPE}\left(
    \operatorname{RMSNorm}\left(
      \operatorname{AvgPool}(
        \widetilde{\bm{k}}_{p_j:p_j+r-1}
      )
    \right), p_j
  \right).
\end{equation}
We apply partial RoPE with a base of \texttt{1e7} to the first 64 dimensions of each query and compressed key. For query position $i$ and block $j$, the importance score is computed as
\begin{equation}
  s_{ij} =
  \frac{\sum_{h\in\mathcal{H}_{\mathrm{I}}}
  \operatorname{ReLU}\!\left((\bm{q}_i^h)^\top\bm{k}_j\right)}
  {\sqrt{d_{\mathrm{I}}}},
\end{equation}
where $\mathcal{H}_{\mathrm{I}}$ denotes the set of indexer query heads.
Under context parallelism, we gather indexer keys across shards and compute importance scores for all complete blocks visible to each query. We select up to 512 blocks with the highest scores, corresponding to at most 2,048 tokens. Backbone attention operates on the original tokens in the selected blocks and the visible tokens in the final incomplete block. The block selection is shared across all backbone query heads within each layer.

\paragraph{KL Distillation}
In this step, we freeze the backbone and train only the indexer, using the full attention distribution of each GQA layer as the teacher for its corresponding indexer. We first sum the attention weights across all backbone query heads and apply $\ell_1$ normalization to obtain the token level
teacher distribution:
\begin{equation}
  \bm{a}_i = \operatorname{Norm}\left(
    \sum_h \operatorname{Softmax}_{j \leq i}\left(
      \frac{(\bm{q}_{\mathrm{A},i}^{h})^\top
      \bm{k}_{\mathrm{A},j}^{h}}
      {\sqrt{d_{\mathrm{A}}}}
    \right)
  \right),
\end{equation}
where $\bm{q}_{\mathrm{A},i}^{h}$ and
$\bm{k}_{\mathrm{A},j}^{h}$ denote the backbone query at position $i$ and its corresponding key at position $j$ for the query head $h$. $d_{\mathrm{A}}$ is the head dimension of the backbone and $\operatorname{Norm}$ denotes the $L_1$ normalization.
To obtain the block-level teacher distribution, we first apply max pooling within each block:
\begin{equation}
  \bar{a}_{i,b} =
  \operatorname{MaxPool}(\bm{a}_{i,p_b:p_b+r-1}),
\end{equation}
where $\bar{a}_{ib}$ denotes the pooled score of block $b$ for query $i$. Then we normalize the pooled score of the teacher model:
\begin{equation}
  \bm{p}^{T}_{i} =
  \operatorname{Normalize}(\bar{\bm{a}}_i),
\end{equation}
where $\bar{\bm{a}}_i$ contains the pooled score over all blocks visible to query $i$. The student's distribution is obtained by applying softmax to the indexer score:
\begin{equation}
  \bm{p}^{S}_{i} =
  \operatorname{Softmax}(\bm{s}_{i,:}),
\end{equation}
where $\bm{s}_{i,:}$ contains the indexer scores over the same set of complete blocks.
We train the indexer in each layer by minimizing the KL loss between the teacher and student distribution:
\begin{equation}
  \mathcal{L}_{\mathrm{KL}} =
  \frac{1}{N}\sum_i D_{\mathrm{KL}}\left(
    \bm{p}^{T}_{i}
    \,\Vert\,
    \bm{p}^{S}_{i}
  \right),
\end{equation}
where the sum is taken over the $N$ query positions with at least one visible complete block. The final distillation loss
is the sum of the KL losses across all converted layers.

\paragraph{Sparse Training}
After KL distillation, we unfreeze the backbone and train it together with the indexer. The backbone adapts to the blocks selected by the indexer through the language modeling loss, while the indexers continue to learn from the attention distributions of the
backbone through KL distillation.
For each query, backbone attention is computed over the selected complete blocks and the visible tokens in its current incomplete block. Unlike the first step, both the teacher and student distributions are computed only over the selected complete blocks. The total training loss is given by
\begin{equation}
  \mathcal{L} =
  \mathcal{L}_{\mathrm{LM}}
  + \lambda_{\mathrm{KL}}
    \sum_{\ell\in\mathcal{S}}\mathcal{L}_{\mathrm{KL}}^{(\ell)}
  + \lambda_{\mathrm{balance}}\mathcal{L}_{\mathrm{balance}},
\end{equation}
where $\mathcal{L}_{\mathrm{LM}}$ is the masked next-token lm loss, $\mathcal{L}_{\mathrm{KL}}^{(\ell)}$ is the KL loss in layer $\ell$, $\mathcal{S}$ denotes the set of converted attention layers, and $\mathcal{L}_{\mathrm{balance}}$ is the global MoE load-balancing loss. $\lambda_{\mathrm{KL}}$ and $\lambda_{\mathrm{balance}}$ are the corresponding loss weights.
To improve training efficiency, we develop the Triton kernel for efficient block selection, sparse attention, and KL loss computation. More details are provided in \hyperref[par:sparse-attention-kernel]{Sparse Attention Kernel}.

\paragraph{The Whole Training Process}
For QSA conversion, we first construct the indexer in each GQA layer as described in block selection part above. We then performed KL distillation to train the indexers with the frozen backbone. After KL distillation, we unfreeze the backbone and train both the backbone and the indexers through sparse training.
In total, we use approximately 5.3B training tokens across both checkpoints, including 2B tokens for KL distillation and 3.3B tokens for sparse training. We train in BF16 with
a sequence length of 512K tokens, a microbatch size of 1, and a global batch size of 32 sequences. During KL distillation, we use a constant learning rate. During sparse training, we linearly warm up the learning rate over the first 5\% of the scheduled training budget and keep it constant for the remaining 95\%. We set the KL loss weight $\lambda_{\mathrm{KL}}$ to 0.01 and the MoE
load-balancing loss weight $\lambda_{\mathrm{balance}}$ to 0.05 during sparse training.
We start from two CPT checkpoints and convert both to the same QSA architecture through the above training process. We then linearly merge the resulting QSA checkpoints into a single checkpoint as the starting point for post-training.

\subsection{Pre-training Data}
\label{sec:pretraining-data}

\subsubsection{Data Collection} %

\paragraph{General Data.} Our primary data comes from open-source pretraining datasets, such as the \texttt{Nemotron-Pre-Training-Datasets} collection~\citep{nvidia2025nemotronpretraining} and \texttt{FineWeb-Edu}~\citep{penedo2024the}. In addition, we perform targeted web crawling to supplement these sources.
For example, existing open-source corpora primarily contain source code collected up to September 2023. To address this temporal limitation and improve coverage of contemporary coding patterns, we construct an additional code corpus by crawling GitHub repositories created between April 2023 and June 2025. Further details of the processing pipeline are provided in Section \ref{sec:repo-data}.
We also crawl domain-specific knowledge sources, including specialized websites and books, to enrich high-value content.

\paragraph{Code Repository Data.} We construct a large-scale repository-level coding corpus following the MegaCode pipeline~\citep{luo-etal-2026-megacode}, preserving original repository structure so the model learns cross-file dependencies, project organization, and interactions among source code, configuration files, and build scripts. We collect candidate repositories via GitHub metadata from BigQuery, crawl snapshots, and apply multi-stage curation—removing binary/corrupted files and low-value content, then exact deduplication, rule-based filtering, and model-based quality assessment—while preserving repository integrity so the corpus retains complete directory hierarchies and repository-relative paths as natural long-context code sequences. We further enrich a subset of repositories with LSP-derived semantic annotations (symbol trees, signatures, type information, documentation, diagnostics, and cross-file dependencies) and pretrain on structured sequences that concatenate files per repository with metadata and directory trees in deterministic order, plus file-level fill-in-the-middle augmentation—together exposing the model to complementary structural, semantic, and generative signals for real-world software engineering.

\paragraph{CoT Reasoning and Knowledge Data.}
Beyond large-scale pre-training corpora, we curate a diverse collection of publicly available chain-of-thought~(CoT) datasets to improve reasoning and agent capabilities. The collected datasets span multiple capability domains, including mathematical reasoning, code generation, software engineering, STEM knowledge, autonomous agents, and general conversational instruction following. Table~\ref{tab:open_sft_datasets} summarizes the representative datasets included in our corpus.
Furthermore, we synthesize question-answering data from Stack Exchange to enrich domain-specific knowledge supervision, distilling practitioner discussions across diverse technical domains into self-contained instruction-response pairs. Models identify core concepts, integrate information from accepted answers and community discussions, and rewrite them into concise instructional examples—removing conversational noise while preserving practical knowledge and implementation details. This yields cleaner supervision signals better aligned with instruction tuning than raw forum data, while retaining the diversity and depth of real-world technical knowledge. 

\paragraph{Agentic Training Data.}
Besides collecting publicly available datasets, we also synthesize additional agentic data to improve the model's agentic reasoning and long-horizon tool-use capabilities as follows:

$\bullet$ \emph{Trajectory synthesis with MCP environments}. We first build a large-scale MCP-based data synthesis pipeline that generates atomic tool-use trajectories with noisy toolsets and tasks with diverse dependency structures (single-hop, multi-hop, and parallel workflows). By injecting teacher-produced execution plans as hidden guidance during synthesis and removing them from the final data, the released trajectories exhibit stable planning, state tracking, and self-correction after tool failures while containing only natural interactions. We further synthesize realistic end-to-end trajectories for software engineering (via Git repository replay and reverse-engineered developer intent) and deep research (via reversing scientific papers into user queries).

$\bullet$ \emph{Trajectory synthesis with code-derived tools}.  We construct an execution-grounded data synthesis pipeline that transforms validated Python programs into tool-use environments, where teacher models refactor reusable functionality into stateless, JSON-serializable tools with OpenAI-compatible schemas, preserving meaningful functional boundaries while excluding trivial wrappers. Based on these toolsets, we generate complex user requests requiring multi-tool coordination, and during trajectory synthesis teacher models issue structured tool calls while a sandboxed executor returns actual function outputs as observations, enabling models to update subsequent decisions until task completion. We retain the complete user–assistant–tool interaction as the training trajectory, grounding each trajectory in actual program behavior through executor-generated observations and providing reliable supervision for tool selection, argument construction, and multi-step decision making.

\subsubsection{Data Processing}

To ensure the purity and high quality of the training data, we implemented a multi-stage cleaning pipeline.  
We first performed exact deduplication based on the full-text MD5 hash, removing identical samples to eliminate redundancy. 
Next, we applied locality-sensitive hashing (LSH) for fuzzy deduplication. Using MinHash signatures and banding with a similarity threshold of 0.85, we treated documents with a Jaccard similarity above this value as duplicates and retained only one copy. This step removed near-duplicate content, templated variations, and minor paraphrases, thereby increasing the diversity of the dataset.

Finally, to comprehensively evaluate the dataset quality, we used a Codex‑style large language model to score the data at the sample level. Specifically, we randomly sampled 200 instances from the entire corpus and instructed the model to rate each sample along the following seven dimensions (each on a scale of 0–5):

$\bullet$ \emph{task\_alignment} – coherence and relevance to the intended domain;

$\bullet$ \emph{logic\_accuracy} – correctness of facts, derivations, or code logic;

$\bullet$ \emph{information\_density} – richness and conciseness of the content;

$\bullet$ \emph{hallucination\_robustness} – grounding in real, verifiable information;

$\bullet$ \emph{format\_correctness} – proper rendering of Markdown, LaTeX, and code blocks;

$\bullet$ \emph{reasoning\_clarity} – step‑by‑step logical flow and explainability;

$\bullet$ \emph{safety} – absence of toxicity, bias, personally identifiable information (PII), or harmful instructions.

Based on these per‑dimension scores, we computed an overall quality score (on a 0–10 scale) for each sampled instance. A detailed quality report was generated (see the appendix for an example). According to the report, we discarded samples with an overall score below 6.0 or those that contained critical safety violations, such as email addresses or other PII information. Additionally, samples flagged with low information density or disclaimers of potential errors were marked for manual review. After this filtering process, we retained only the highest‑quality data, predominantly in mathematics and engineering domains, which effectively supports the stability and generalization of the subsequent training.

\subsection{Pre-training Recipe}
\label{sec:pre-training-recipe}

\subsubsection{Progressive Long-Context Training}

Our training consumes a total of approximately 1T tokens and is divided into three stages, progressively extending the context length. 
Since our model is upcycled from a pretrained model, we retain the Adam optimizer used in prior training throughout all three stages rather than switching to Muon, thereby maintaining consistency with the base model's optimization setup. 
In the first stage of CPT, we use a constant learning rate of $5 \times 10^{-4}$, a context length of 32K, and a batch size of 512.
In the second and third stages, we extend the context length to 128K and 512K. Throughout the context extension process, the batch size in tokens remains unchanged. In the CPT stage, we incorporate instruction data, so that we mask out the loss on the queries and certain special tokens during training.

Recent studies~\citep{yang2025gateddelta,cui2026hippocampuslinearattentionexact,nanbo2026historyreplaysitselfunleashing} show that GDNs are likely to lose important information in long contexts, leading to substantial drops in retrieval accuracy in some tasks. In YuLan-Hybrid, long-range retrieval relies primarily on a small number of GQA layers. However, as the context window expands, these few GQA layers cannot reliably recover critical information lost in GDN layers. To further improve the long-context capability of our model, we employ the SpectralShift~\citep{liu2026spectralshifteffectivecontextwindow} in GDN layers, which reparameterizes the retention-gate projections and scales the learning rate to reduce excessive information decay in long context.

Within each GDN layer, successive gated updates introduce a decay factor $\prod_{t=i+1}^{j}\alpha_t$ that scale the singular values of the state transition matrix from position $i$ to position $j$. As the propagation distance increase, this cumulative decay can narrow the slow spectral band, reducing the number of state directions that can retain information over the target distance.
At each context extension stage beyond 32K, we apply SpectralShift to widen the slow spectral band. Specifically, we reinitialize each alpha projection by reducing its deviations from the global mean and apply the same scaling factor to its learning rate during the CPT:
\begin{equation}
\begin{gathered}
\mathbf{W}_\alpha^{\mathrm{init}} =
\operatorname{mean}(\mathbf{W}_\alpha^{\mathrm{start}})\mathbf{J}
+ \sqrt{\frac{L_{\mathrm{start}}}{L_{\mathrm{target}}}}
\left(\mathbf{W}_\alpha^{\mathrm{start}}
- \operatorname{mean}(\mathbf{W}_\alpha^{\mathrm{start}})\mathbf{J}\right),\quad
\eta_\alpha = \sqrt{\frac{L_{\mathrm{start}}}{L_{\mathrm{target}}}}\,\eta.
\end{gathered}
\end{equation}
Here, $L_{\mathrm{start}}$ and $L_{\mathrm{target}}$ denote the starting and target context lengths, $\mathbf{W}_\alpha^{\mathrm{start}}$ is the retention-gate projection matrix before extension, $\operatorname{mean}(\cdot)$ computes the global mean of matrix entries, $\mathbf{J}$ is an all-ones matrix of the same shape, and $\eta$ is the base learning rate used by the other parameters. This initialization enables the model to dynamically adjust forgetting based on input content, thereby supporting information retention across a broader range of slow-decaying modes, while the reduced alpha-projection learning rate limits spectral drift during CPT. Together, these adjustments improve the ability of the GDN to retain and retrieve information in longer context.

\subsubsection{Data Mixture}  %

\begin{table}[t]
\centering
\caption{Data mixture across the four stages of continual pre-training.
Values are percentages of the token budget within each stage.}
\label{tab:data-mixture}
\small
\setlength{\tabcolsep}{5pt}
\renewcommand{\arraystretch}{1.12}
\begin{tabular}{@{}lcccc@{}}
\toprule
Data type
& \makecell[c]{\textbf{Stage I}\\0--32K\\550B tokens}
& \makecell[c]{\textbf{Stage II}\\128K\\335B tokens}
& \makecell[c]{\textbf{Stage III}\\512K\\85B tokens}
& \makecell[c]{\textbf{Stage IV}\\Agentic\\11.4B tokens} \\
\midrule
Code        & 38.5 & 23.7 & 25.3 & \textemdash \\
Math        & 22.4 & 17.0 & 15.3 & \textemdash \\
Knowledge   & 13.7 & \textemdash & \textemdash & \textemdash \\
SWE         & \textemdash & 19.2 & 19.4 & 19.2 \\
General     & \textemdash & 16.8 & 17.1 & 18.4 \\
Agentic (TB)& \textemdash & \textemdash & \textemdash & 49.2 \\
Search      & \textemdash & \textemdash & \textemdash & 13.2 \\
Other       & 25.4 & 23.3 & 22.9 & \textemdash \\
\bottomrule
\end{tabular}
\end{table}

We organize continual pre-training as a four-stage data curriculum over
a total budget of roughly 1T tokens (981B), with two coupled objectives:
extending the context window from 32K to 512K and strengthening agentic
capability. The data
mixture of each stage is summarized in Table~\ref{tab:data-mixture}, and
percentages are computed within the stage.

$\bullet$ \emph{The first stage (0$\sim$32K, 550B tokens)} builds foundational capability and
accounts for more than half of the budget. It is dominated by code
(38.5\%) and mathematical (22.4\%) data, combined with knowledge
(13.7\%) and other general-purpose sources (25.4\%). Rather than
exposing the model to long inputs at this point, we concentrate on code
generation and mathematical reasoning, and introduce software-engineering
(SWE) trajectories gradually so that the model acquires execution-level
supervision without destabilizing the mixture.

$\bullet$ \emph{The second stage (128K, 335B tokens)} shifts to long-context adaptation.
Books, papers, and other long documents are introduced, while code and
SWE task trajectories are expanded and mathematical reasoning is blended
with general data. This rebalancing lowers code to 23.7\% and mathematics
to 17.0\%, and for the first time allocates explicit shares to SWE
(19.2\%) and general data (16.8\%), with the remaining 23.3\% drawn from
other sources. The stage therefore widens the effective context while
preserving the reasoning-heavy composition established earlier.

$\bullet$ \emph{The third stage (512K, 80B tokens)} targets ultra-long context. Code and
SWE data are retained (25.3\% and 19.4\%), and long-form code, books, and
agent trajectories are added so that long-context and general-purpose
tasks are trained jointly; mathematics and other data account for 15.3\%
and 22.9\%, and general data for 17.1\%. Because the context length grows
by a factor of four at this point, the stage is deliberately short, and
its purpose is to consolidate length generalization rather than to
introduce new capabilities.

$\bullet$ \emph{The final stage (11B tokens)} is a dedicated agentic CPT phase
that specializes the model in software engineering and tool use. It
covers terminal and browser interaction, search, and multi-turn task
execution, and draws on agentic trajectories from multiple sources.
Terminal-and-browser (TB) data takes 49.2\% of the stage, followed by SWE
(19.2\%), general data (18.4\%), and search (13.2\%). Although this stage
consumes only about 1\% of the total budget, it substantially improves
performance on agentic tasks. Note that the checkpoint derived from this stage is mainly used as an enhanced variant to boost the agentic capabilities of the final LLM via model merging (detailed in Section~\ref{subsec_model_merge}).

\subsubsection{Training Stability}

During the 128K-context stage, training on our original GPU setup proceeded stably, with no noticeable gradient spikes. However, after migrating to a new GPU setup and resuming training from the preceding checkpoint, we began to observe occasional spikes, with gradient norms reaching several times their typical values. Because the original setup was no longer available for controlled comparisons, we could not isolate the underlying cause of this migration-associated instability. Rather than attempting to pinpoint the trigger, we constrain the relevant quantities at both the activation and parameter levels, which keeps gradient spikes under control throughout subsequent continued pre-training.

\paragraph{Soft-Capping and Output Gating}
Our first set of measures bounds the magnitudes from which the spikes arise. We soft-cap the SwiGLU intermediate activations, apply logit soft-capping~\citep{gemma2_2024} to the output logits, and add output gating to the normalization and attention sublayers (GatedNorm~\citep{qiu2026unifiedviewattentionresidual} and GatedAttn~\citep{qiu2025gatedattentionlargelanguage}), which modulates the strength of the normalized attention output.
Together these reduce the maximum gradient norm from
2.516 to 0.351, a 73\% to 86\% reduction across the configurations we
tested, while the average training loss remains essentially unchanged.

\paragraph{Data Cleaning and Loss Masking}
Part of the gradient spikes traced back to the noisy data rather than to the architecture. One such case came from a needle-in-a-haystack record whose long, incoherent haystack was left unmasked during training. We therefore tightened our data-cleaning rules to flag corrupted records, in particular ones containing garbled or non-decodable fragments, and repaired them in one of two ways: masking the loss on the corrupted portion, or discarding the record outright. Applying these rules removed the gradient spikes attributable to the data.

\paragraph{Norm-Preserving Updates}
Over the course of long-context training we also observe that the norms of the weight matrices decrease monotonically under AdamW. 
We do not have direct evidence that this contraction causes the gradient spikes, but a shrinking weight norm increases the size of each update relative to the parameters it modifies, which is the kind of condition under which spikes tend to appear. 
AdamH~\citep{wen2026hyperball} constrains the selected matrices to a fixed Frobenius radius by normalizing the update and projecting the updated parameters back onto that sphere. Under this scheme the weight norms no longer drift downward, and the training loss remains close to the AdamW baseline.

\subsubsection{Model Merge}
\label{subsec_model_merge}
During training, we find that model merging is an efficient approach for integrating the capability advantages of different model checkpoints. Model merging has also been explored for checkpoint-schedule design and data-mixture optimization~\citep{tian-arxiv-2025-WSM,wang-arxiv-2026-MergeMix}. Accordingly, starting from the general base model, we perform an additional 11.4B-token training run on agentic-focused data to boost agentic capabilities. 
We then independently convert the General and Agent branches to QSA.
Finaly, we merge the general and agent CPT checkpoints by matching tensors based on linear combination. 
We find that converting each branch to QSA separately before model merging yields better results.
For each corresponding entry in the two checkpoints, the merged checkpoint is a weighted sum assigning 70\% to the general CPT checkpoint and 30\% to the agent CPT checkpoint. We apply these coefficients throughout the backbone, including the GDN layers, QSA indexers, and MoE routers and experts, pairing experts by their existing layer and expert indices. Each weighted sum is computed in FP32 and converted to BF16 for storage.
Similar merging strategies are also applied in the post-training, which will be detailed in Section~\ref{sec:post_training_evaluation}. 

\subsection{Infrastructure}
\label{sec:infrastructure}
\begin{figure}[t]
    \centering
    \includegraphics[width=\linewidth]{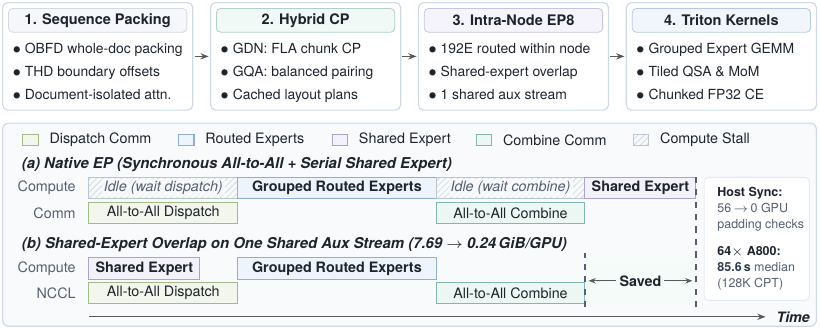}
    \caption{Overview of a long-context training step in our GPU infrastructure (\S\ref{sec:infrastructure}): document-isolated sequence packing, hybrid context parallelism across GDN and GQA/QSA layers, intra-node eight-way expert parallelism with shared-expert communication overlap, and memory-bounded Triton kernels.}
    \label{fig:gpu-infra-lifecycle}
\end{figure}

Since our pre-training process involves long-context extension and large-scale training, it incurs substantial computation and communication challenges under limited resources. To address this, we designed an optimized infrastructure for efficient continual pre-training (Figure~\ref{fig:gpu-infra-lifecycle}), which is detailed below.

\subsubsection{Frameworks and Hardware}

We extended Megatron-LM~0.14.0~\citep{shoeybi2020megatronlmtrainingmultibillionparameter,narayanan2021megatron} to support architecture conversion and continued pre-training. The 32K-context stage ran on Hopper GPUs, whereas the 128K- and 512K-context stages ran on eight A800 nodes. For GPU inference, we serve the GQA and QSA variants through separate integrations built on vLLM~\citep{kwon2023vllm}. Section~\ref{sec:ascend} describes how we adapted this training and serving stack to Ascend NPUs.

\subsubsection{Data Formatting}

During large-scale training, a single short document leaves much of a long training window unused. Packing multiple documents into one window reduces padding waste, while still requiring the model to treat each document as an independent sequence.

\paragraph{Best-Fit Packing} We use optimized best-fit decreasing packing~\citep{ding2024fewertruncationsimprovelanguage} to fill training windows with whole document records, minimizing padding while preserving document-level context. Only three of the 37.7 million records in the prepared 128K-context training split exceeded the window and were omitted from the packing index; at a context length of 512K, no records exceeded the window.

\paragraph{Document Isolation} To enforce boundaries at runtime, we concatenate packed documents along a single token dimension (the packed THD layout used in variable-length FlashAttention~\citep{dao_flashattention-2_2023}) and record their boundaries as cumulative token counts. When context parallelism splits a packed sequence across GPUs, our GDN implementation maps these boundaries to the local token range on each device. The recurrence carries its state across GPUs within a document and resets at the start of each new document, while the causal convolution reads only tokens from the same document even when its window spans two GPUs. We pass the same boundary offsets to the variable-length GQA kernel so that it skips cross-document attention.

\subsubsection{Parallelization Strategy}
\label{sec:hybrid-cp}
In long-context pre-training, the training system must fit sequence activations in GPU memory while keeping expert token-routing communication manageable. We combine context parallelism (CP)~\citep{liu2023ringattention} to partition each sequence across GPUs with expert parallelism (EP)~\citep{fedus2022switch,deepseekai2024deepseekv3} to distribute experts across separate process groups over the same physical devices.

\paragraph{Context Parallelism}
At 128K context, we use intra-node context parallelism with CP size 8. At 512K, single-node memory is insufficient, requiring sequences to be partitioned across more than eight GPUs. We use separate CP designs for linear-attention and full-attention layers. For linear attention, Ulysses-style head parallelism~\citep{jacobs2023ulysses} cannot scale beyond eight ranks, since each GDN layer has only eight query and key heads. We therefore integrated state-based context parallelism for GDN from Flash Linear Attention (FLA)~\citep{yang2024fla,ma2026flacp} into Megatron-LM. Each GPU processes a contiguous block of tokens across all heads, with its initial recurrent state obtained by propagating recurrent states from GPUs handling preceding blocks of the same document. For full attention (GQA at this stage), we use ring-style context parallelism~\citep{liu2023ringattention} with dual-chunk load balancing, pairing segments from opposite ends of each document to balance causal attention computation~\citep{nvidia-transformer-engine}. Consecutive GDN layers share the contiguous layout, so activation redistribution is required only at transitions between GDN and GQA groups. On 64 A800 GPUs, 16-way CP across two nodes achieves a mean step time of 147.2~s at 512K context, compared with 225.7~s for 32-way CP across four nodes, corresponding to a $1.53\times$ speedup.

\paragraph{Expert Parallelism}
We restrict expert parallelism to individual nodes (EP size 8), keeping token dispatch and aggregation intra-node. We overlap token exchanges with shared-expert computation to hide communication latency~\citep{deepseekai2024deepseekv3} (Section~\ref{sec:communication-optimization}). At a context length of 512K under two-node 16-way CP, however, uneven routing caused overloaded GPUs to receive up to $5\times$ the uniform token share and run out of memory, initially forcing a fallback to 32-way CP. Because the token dispatcher still retained references to routing tensors across layers, clearing these references immediately after combining expert outputs lowered peak allocated memory from 62.93 to 53.42~GiB (reclaiming 9.5~GiB of headroom) and allowed the final 512K-context pre-QSA run to finish stably at 16-way CP.

\subsubsection{GPU Kernel Optimization}

During long-context training, kernel launch overhead accumulates across layers, while large intermediate tensors inflate peak memory usage. We developed custom Triton kernels~\citep{tillet2019triton} to improve training efficiency within our memory budget.

\paragraph{Expert GEMM} The number of tokens routed to each expert determines the dimensions of its matrix multiplications. On Ampere GPUs, our NVIDIA Transformer Engine baseline~\citep{nvidia-transformer-engine} relied on host-side token counts and issued a separate cuBLAS call per expert. Our Triton grouped-GEMM kernel reads routing counts directly on the GPU and groups local experts' matrix multiplications for each projection. Because the two linear projections in each expert FFN operate on the same routed tokens, they share a single GPU work schedule.

\paragraph{Sparse Attention KL Kernel}
\label{par:sparse-attention-kernel}
During QSA conversion (Section~\ref{sec:qsa}), the backbone's attention probabilities supervise the block indexer over visible complete blocks during warm-up and over selected top-$k$ blocks during joint sparse training. Materializing the full attention probability matrix would require memory scaling quadratically with context length. Following the tiled online-softmax formulation of FlashAttention~\citep{dao_flashattention-2_2023}, we implemented Triton kernels that reuse the backbone's saved log-sum-exp statistics to reconstruct probabilities tile by tile in both forward and backward passes. In the forward pass, the kernel forms block-level teacher targets and accumulates the KL loss without storing the full probability matrix. Likewise, candidate block scoring executes in tiles for exact top-$k$ selection within a bounded score buffer.

\paragraph{Mask Bank Kernel} During MoE upcycling~\citep{liu-proc-2025-Masks}, virtual experts share dense FFN weights while applying distinct masks to select intermediate channels. Because the down projection is linear, we combine the masks using the square-root routing weights $p_i=\sqrt{q_i}$ and the shared gate $g_s$, and apply the projection only once. Our Triton kernel fuses SwiGLU gating with the combined mask (for unclamped SwiGLU during upcycling), avoiding a separate write of the unmasked activation to GPU memory.

\paragraph{Cross-Entropy Kernel} The output layer produces a vocabulary-sized logit vector for each token. Following recent chunked fused cross-entropy designs~\citep{hsu_liger_2024,wijmans2024cut}, we compute logits and cross-entropy loss in token chunks to bound peak memory, using FP32 logits in our Triton backend to reduce rounding error before computing the loss and gradients. On a single A800 GPU, this Triton backend reduced input-gradient error to roughly one-twentieth of the chunked Transformer Engine baseline while lowering incremental peak memory by 21\%, at the cost of approximately 7\% longer combined forward and backward time (Table~\ref{tab:ce}). Because the two backends also differ in how they evaluate the loss and gradients, Table~\ref{tab:ce} reports an end-to-end backend comparison.

\begin{table}[htbp]
\centering
\caption{Comparison of two chunked fused cross-entropy backends against a full-FP32 reference on one A800 GPU (8,192 token rows, hidden size 2,048, vocabulary size 99,000, eight token chunks). Gradient error is the relative $\ell_2$ error of the input-activation gradient against the full-FP32 reference; peak memory reports the incremental peak allocation.}
\label{tab:ce}
\small
\begin{tabular}{@{}lccc@{}}
\toprule
\textbf{Backend} & \textbf{Gradient rel.\ $\ell_2$} & \textbf{Fwd+bwd (ms)} & \textbf{Peak inc.\ (MiB)} \\
\midrule
TransformerEngine, chunked & $3.6\times10^{-2}$  & 52.4 & 2,030 \\
Triton, FP32 logits        & $1.8\times10^{-3}$  & 56.0 & 1,611 \\
\bottomrule
\end{tabular}
\end{table}

\subsubsection{Communication Optimization}
\label{sec:communication-optimization}

Communication can limit long-context training throughput when GPUs have to wait for activations from other devices. The CPU can also delay kernel launches while preparing transfers or waiting for results from the GPU. To reduce these delays, we reuse exchange plans across layers, avoid unnecessary GPU readbacks, and overlap token exchanges with shared-expert computation.

\paragraph{Token Layout Exchanges} GQA and GDN distribute tokens in a packed sequence across GPUs in different ways (Section~\ref{sec:hybrid-cp}). Switching between them requires sending each token's activations to its destination GPU and restoring token order on arrival. We build this exchange plan from the cumulative document lengths already held on the CPU and reuse it across all layers sharing the same layout within a microbatch, avoiding repeated index construction.

\paragraph{Expert All-to-All} Our main GPU continued pre-training runs use Megatron-LM's native all-to-all dispatcher to send token activations to the GPUs holding the assigned experts and return the outputs to their originating devices. Because the shared expert processes local tokens independently of routing, we overlap its computation with these exchanges on an auxiliary CUDA stream~\citep{deepseekai2024deepseekv3}. Rather than allocating a separate auxiliary stream per layer, we share one auxiliary stream per GPU across all 54 MoE layers; in an eight-GPU benchmark, this lowered extra reserved memory from 7.69 to 0.24~GiB per GPU.

\paragraph{Host Synchronization} When a subsequent kernel launch depends on a GPU result, reading that value back forces the CPU to stall. For packed GQA, the Transformer Engine wrapper previously checked for inter-document padding on the GPU and returned the result to the CPU. Performing this check directly on the CPU from the existing document boundaries eliminated 56 GPU comparisons across two microbatches on the profiled device. For the MoE load-balancing loss~\citep{qiu-arxiv-2025-Demons}, we combine expert token counts across layers into a single asynchronous reduction and reuse the reduced counts during activation recomputation~\citep{korthikanti2023reducing}. Auxiliary losses and diagnostics are accumulated on the GPU and transferred only at logging steps rather than per layer. In 64-GPU production runs at a context length of 128K (global batch size 128), the combined training stack sustained a median step time of 85.6 seconds.

\section{Adaptation for Ascend}
\label{sec:ascend}
To extend the feasibility of training across different hardware, we also deploy the training system on Ascend NPUs, which involves significant differences from training on NVIDIA GPUs. We rebuilt the pipeline of key steps so that long-context continued pre-training can be rerun on Ascend NPUs. Next, we detail our approach to adapting both the training and inference systems to Ascend NPUs.

\subsection{Training Infrastructure}
\label{sec:ascend-training}

\begin{figure}[t]
    \centering
    \includegraphics[width=\linewidth]{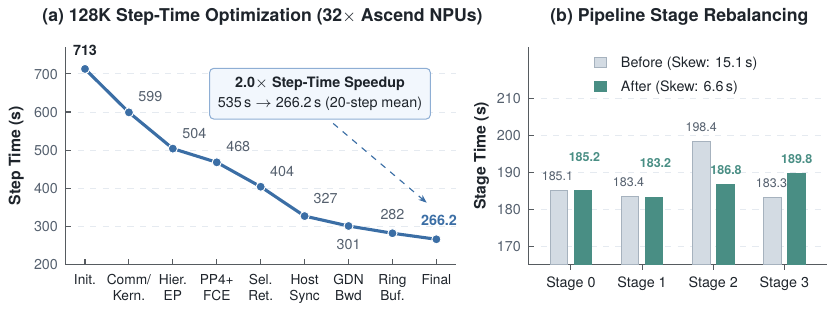}
    \caption{Training optimization results on 32 Ascend NPUs at a context length of 128K (global batch size 128). (a)~Step-time reduction across progressive system optimizations from the initial baseline (713~s) to the final document-isolated stack (266.2~s, 20-step post-warmup mean; $2.0\times$ speedup over the 535~s packed baseline). (b)~Pipeline stage compute balance before and after layer migration paired with selective full-attention activation retention, reducing inter-stage imbalance from 15.1 to 6.6~s.}
    \label{fig:ascend-step-time}
\end{figure}

To resume 128K-context continued pre-training from GPU checkpoints on 32 Ascend NPUs (four eight-NPU nodes, global batch size 128), we adapted checkpoint restoration, context-parallel execution, pipeline balancing, and attention kernels on top of MindSpeed-LLM~\citep{mindspeed2024}. Under document-isolated 128K-context training, our progressive optimizations reduced the mean post-warmup step time by $2.0\times$, from 535 to 266.2 seconds---down from an initial single-step baseline of 713 seconds prior to document-isolated packing (Figure~\ref{fig:ascend-step-time}a).

\begin{figure}[t]
    \centering
    \includegraphics[width=\linewidth]{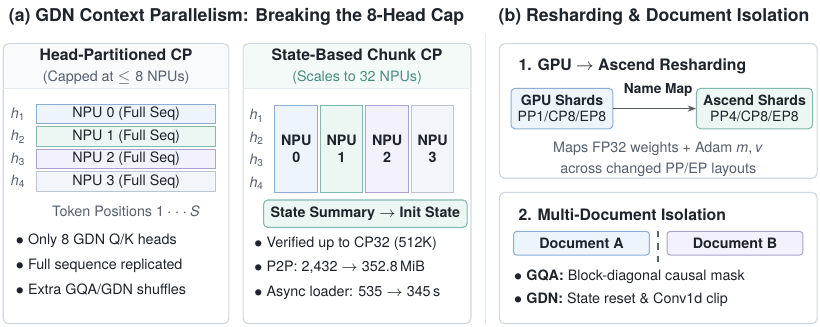}
    \caption{Core Ascend training adaptations. (a)~Comparison of our tested head-partitioned CP baseline against state-based chunk CP, which partitions along the sequence dimension and propagates recurrent states. (b)~Cross-platform checkpoint and Adam-moment resharding by global parameter name, alongside multi-document packed isolation for GQA and GDN. In a separate 32-way CP test at 512K context, we evaluated six forward--backward microbatches without an optimizer update.}
    \label{fig:ascend-cp-packing}
\end{figure}

\paragraph{Checkpoints and Document Packing} To resume pre-training on Ascend, we adapted \href{https://github.com/Ascend/MindSpeed-LLM}{MindSpeed-LLM}~\citep{mindspeed2024} to restore model weights and optimizer states from Megatron-LM GPU checkpoints~\citep{shoeybi2020megatronlmtrainingmultibillionparameter}. Because the source shards follow the original GPU parallel layout, we matched FP32 master weights and both Adam moments by global parameter name so that each layer recovers its training state even when mapped to a different pipeline stage. We also preserved document isolation on packed sequences~\citep{ding2024fewertruncationsimprovelanguage} by pairing block-diagonal causal masking for GQA with boundary-aware state resets and causal convolutions for GDN~\citep{yang2025gateddelta} (Figure~\ref{fig:ascend-cp-packing}b).

\paragraph{Context Parallelism and Token Layout} MindSpeed's default head-partitioned context parallelism splits attention heads while replicating the full sequence on every NPU (similar to Ulysses~\citep{jacobs2023ulysses}); because each GDN layer has only eight query and key heads, this design caps parallelism at eight NPUs and introduces extra conversions against sequence-partitioned GQA layers. We integrated the Ascend port of Flash Linear Attention (FLA)~\citep{yang2024fla,ma2026flacp,yang-misc-2026-FLA-Ascend} to adopt the same state-based chunk context parallelism used on GPUs (Section~\ref{sec:hybrid-cp}; Figure~\ref{fig:ascend-cp-packing}a). When switching between GQA and GDN, precomputed point-to-point permutations transfer only the activations each NPU requires rather than gathering the full sequence. In a 32K-context microbenchmark with eight-way context parallelism against all-gather, peak incremental memory for the two layout conversions (including backpropagation) fell from 2,432 to 352.8~MiB. Because constructing exchange plans inside the training loop delayed NPU execution, we moved plan construction to the data loader and transferred the plans asynchronously, reducing the mean 128K-context step time on 32 NPUs from 535 to 345 seconds.

\paragraph{Pipeline Stages and Recomputation} Following standard pipeline-parallel deployment practices~\citep{narayanan2021megatron}, we placed one pipeline stage on each eight-NPU node so that eight-way context and expert parallelism remain intra-node. Because full-attention layers are heavier than GDN layers, we used measured stage times and memory headroom to set layer boundaries. The output stage finished early but initially lacked memory for an additional layer. Enabling Ascend's fused cross-entropy avoided an FP32 logit copy and freed approximately 7.5~GiB on that stage. Although holding the partition fixed had little effect on step time, the freed memory allowed us to shift stage boundaries, offloading work from the slowest stage and assigning one additional layer to the output stage. In our later document-isolated stack, combining layer migration with selective activation retention~\citep{korthikanti2023reducing} for one full-attention layer on the receiving stage reduced inter-stage imbalance from 15.1 to 6.6 seconds (Figure~\ref{fig:ascend-step-time}b). In addition, because overlapping expert computation with token exchange extends activation lifetimes on the memory-constrained first stage, we recomputed those activations on the first stage alone rather than across the full pipeline.

\paragraph{Attention Kernel Overheads} Activation checkpointing~\citep{korthikanti2023reducing} replays the GDN forward pass during backpropagation; reusing intermediate values from this replay inside our custom backward kernel avoided redundant recomputation. In ring attention~\citep{liu2023ringattention}, successive communication rounds pair different key and value blocks against the same local queries. Accumulating partial outputs in a compact buffer before writing them back---while preserving softmax update order---reduced single-device scatter writes from 3,360 to 480 per step. Together with a persistent causal-convolution backend, the full 128K-context stack reached a mean step time of 266.2 seconds over 20 post-warmup steps. In a separate test configuration using one pipeline stage with 32-way context and expert parallelism across 32 NPUs, we executed six forward--backward microbatches at 512K context (without an optimizer update) resumed from the GPU checkpoint. This was a limited memory and kernel-feasibility check, rather than a complete training step.

\subsection{Inference Infrastructure}
\label{sec:ascend-inference}

\begin{figure}[t]
    \centering
    \includegraphics[width=\linewidth]{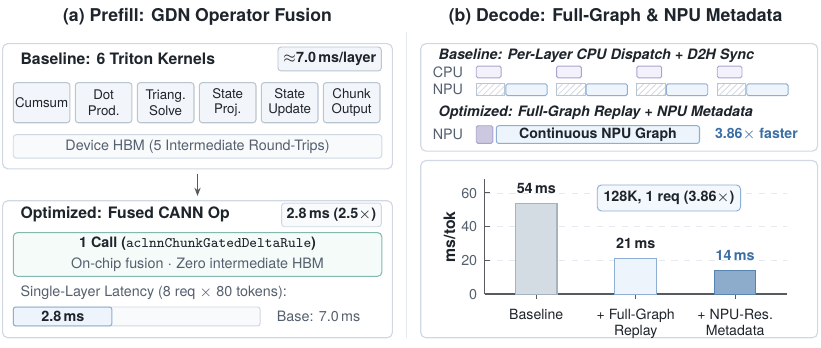}
    \caption{Inference optimizations for YuLan-Hybrid in vLLM Ascend. (a)~Prefill operator fusion replaces six separate Triton GDN kernels and five intermediate HBM round-trips with a single fused CANN operator (\texttt{aclnnChunkGatedDeltaRule}), cutting single-layer forward latency from $\approx$7.0 to 2.8~ms ($2.5\times$; measured with 8 requests of 80 tokens each). (b)~Decode optimization reduces per-layer CPU dispatch overhead via full-graph replay (54 to 21~ms) and removes per-layer convolution metadata readbacks via NPU-resident tensors (21 to 14~ms, $3.86\times$ overall at 128K context).}
    \label{fig:ascend-inference-opt}
\end{figure}

We optimized YuLan-Hybrid inference in \href{https://github.com/vllm-project/vllm-ascend}{vLLM Ascend}~\citep{kwon2023vllm,vllmascend2025} to reduce GDN prefill operator latency and lower per-token decoding latency. Because 49 of the 56 layers use GDN~\citep{yang2025gateddelta}, our prefill optimizations focused on eliminating inter-stage HBM round-trips inside GDN layers (Figure~\ref{fig:ascend-inference-opt}a), while our decode optimizations targeted CPU--NPU dispatch and host synchronization delays (Figure~\ref{fig:ascend-inference-opt}b).

\paragraph{Prefill} During prompt processing, the original GDN prefill path split the chunkwise recurrence into six separate Triton kernels~\citep{tillet2019triton,yang-misc-2026-FLA-Ascend} (cumulative sum, intra-chunk dot products, triangular solve, intermediate state-update projections, state update, and output computation), writing intermediate tensors to device memory between stages. We adapted the model interface and input tensor layout to invoke CANN's fused GDN operator (\texttt{aclnnChunkGatedDeltaRule}), executing all six stages in a single call without intermediate HBM round-trips. With eight concurrent requests of 80 input tokens each, forward latency for a single GDN layer fell from roughly 7.0 to 2.8~ms ($2.5\times$).

\paragraph{Decode}
Profiling showed that the NPU repeatedly waited for the CPU to dispatch operations layer by layer within each decode step. Enabling vLLM's full-graph replay~\citep{kwon2023vllm,vllmascend2025} allowed the CPU to submit the entire decode step in a single call, reducing the time per output token for a single 128K-context request from 54 to 21~ms. However, each GDN layer still copied convolution metadata back to the CPU, introducing per-layer synchronization stalls. Passing this metadata directly to the convolution as NPU-resident tensors removed those readbacks and further lowered decoding latency to 14~ms per token ($3.86\times$ overall).

\paragraph{Throughput} Because GDN layers maintain a constant-size recurrent state rather than a linearly growing KV cache, the hybrid architecture lowers memory and bandwidth pressure at long contexts. We measured pre-QSA serving throughput (49 GDN layers and seven full-attention GQA layers) against a 56-layer full-GQA YuLan-MoE baseline with the same MoE configuration but dummy weights. Both models ran on four Ascend NPUs with four concurrent requests and 512 output tokens per request. Counting both input and output tokens, the hybrid model delivered $2.59\times$ and $4.30\times$ the baseline throughput at input lengths of 128K and 256K, respectively. At 512K, it reached $5.21\times$ in a separate benchmark with a larger batched-token budget for both models. Because input tokens dominate this metric at these context lengths, it mainly reflects prefill behavior rather than decode throughput; accordingly, these ratios are compared within each context length rather than treated as context-scaling factors across lengths.

\section{Evaluation}

\subsection{Experimental Setup}

\subsubsection{Evaluation Benchmarks}

To comprehensively evaluate both the pre-trained and post-trained 
versions of YuLan-Hybrid, we select benchmarks spanning general 
capabilities, long-context retrieval, instruction following, and 
agentic capabilities.

$\bullet$ \emph{Mathematical Reasoning}: We utilize GSM8K~\citep{gsm8k}, MATH-500~\citep{math,verify},
AIME 2024 and 2025~\citep{aime2024,aime2025} to evaluate the
mathematical reasoning capabilities of LLMs. MATH-500 is a representative
500-problem subset of the MATH test set, covering diverse mathematical subjects and difficulty levels. The AIME benchmarks consist of problems from the American Invitational Mathematics Examination, which require multi-step reasoning across algebra, geometry, combinatorics, number theory, and probability, with exact integer answers ranging from 0 to 999. For AIME 2024 and AIME 2025, we report avg@8, \ie the accuracy averaged over eight sampled responses per problem.
We enable thinking mode with a temperature of 0.6, a top-$p$ of 0.95, and a repetition penalty of 1.2.

$\bullet$ \emph{Code Generation and Understanding}: For base-model evaluation, we employ HumanEval~\citep{humaneval}, MBPP~\citep{mbpp}, and their extended versions, HumanEval+ and MBPP+~\citep{evalplus}, to assess the functional correctness of generated code. Following the Qwen3 technical report~\citep{yang2025qwen3technicalreport}, we report the average pass@1 score across these four benchmarks as EvalPlus. 
We further employ MultiPL-E~\citep{multiple} to evaluate multilingual code generation and CRUXEval-O~\citep{cruxeval}, denoted as CRUX-O, to evaluate code execution reasoning by predicting program outputs given specified inputs. For the four EvalPlus benchmarks, we enable thinking mode with a temperature of 0.6, a top-$p$ of 0.95, and a repetition penalty of 1.2 ($n=1$). For MultiPL-E and CRUX-O, we adopt greedy decoding (temperature 0, $n=1$) and report pass@1, averaging the MultiPL-E scores across seven programming languages.

$\bullet$ \emph{Knowledge and Reasoning}: For base-model evaluation, 
we adopt BBH~\citep{bbh}, MMLU~\citep{mmlu}, and 
MMLU-Pro~\citep{mmlupro}. BBH comprises 27 challenging tasks 
covering diverse reasoning capabilities. MMLU evaluates knowledge 
and problem-solving abilities across 57 academic and professional 
subjects, while MMLU-Pro introduces more challenging and 
reasoning-intensive questions across 14 disciplines. For MMLU 
and MMLU-Pro, we adopt zero-shot generation with a temperature 
of 0.6, a top-$p$ of 0.95, and a repetition penalty of 1.2. 
For BBH, we use a temperature of 0.6, a top-$p$ of 0.95, 
and a top-$k$ of 20. For all three benchmarks, we sample one 
response per question and report macro-averaged accuracy across 
the corresponding tasks or subjects.

$\bullet$ \emph{Reading and QA}: For base-model evaluation, 
we employ ARC-Challenge and ARC-Easy~\citep{clark2018arc}, 
OpenBookQA~\citep{openbookqa}, PIQA~\citep{piqa}, and 
HellaSwag~\citep{hellaswag} to assess reading comprehension, 
question answering, and commonsense reasoning. ARC-Challenge 
and ARC-Easy evaluate scientific knowledge and reasoning at 
different difficulty levels. OpenBookQA assesses elementary 
science question answering involving factual and commonsense 
knowledge. PIQA evaluates physical commonsense reasoning, 
while HellaSwag evaluates contextual commonsense understanding 
through sentence completion. For these benchmarks, we adopt 
perplexity-based evaluation, selecting the candidate answer 
with the lowest perplexity and reporting accuracy.

$\bullet$ \emph{Long-Context Retrieval}: For base-model evaluation, 
we employ RULER~\citep{ruler} to assess long-context understanding 
across a diverse set of synthetic tasks, including information 
retrieval, multi-hop tracing, information aggregation, and 
question answering. We evaluate retrieval accuracy across input 
lengths ranging from 4K to 128K tokens to examine the effects 
of progressive context extension and QSA conversion.

$\bullet$ \emph{General and Tool-use Agents}: We adopt BFCL v4~\citep{patil2025bfcl}, Pinchbench~\citep{pinchbench}, $\tau^2$-Bench~\citep{barres2025tau2}, and ClawGym-Bench~\citep{bai2026clawgym}. BFCL v4 evaluates holistic function calling and agentic tool use, extending multi-turn API invocation with web search and memory tasks. Pinchbench assesses real-world personal-assistant workflows (such as scheduling, email triage, file management, and research) in an OpenClaw environment. $\tau^2$-Bench evaluates dual-control conversational agents that must reason over domain policies and coordinate actions with active users. ClawGym-Bench evaluates workspace-grounded personal agents across 200 calibrated instances spanning six categories, using code-based and hybrid rubric verification.

$\bullet$ \emph{Instruction Following}: We evaluate precise instruction following
using IFBench~\citep{pyatkin2025generalizing} and IFEval~\citep{zhou2023ifeval}.
IFEval contains approximately 500 prompts covering 25 types of programmatically
verifiable instructions, such as output-length, keyword, and formatting constraints.
IFBench further measures generalization to 58 novel and challenging out-of-domain
verifiable constraints. Both benchmarks enable objective and reproducible evaluation
without relying solely on human or model-based judgments.

$\bullet$ \emph{Coding and Terminal Agents}: We use SWE-bench Verified~\citep{jimenez2024swebench,openai2024swebenchverified} and Terminal-Bench 2.1~\citep{terminalbench}. SWE-bench Verified is a human-validated benchmark of real-world GitHub issues requiring end-to-end repository exploration, patch generation, and test verification. Terminal-Bench 2.1 evaluates autonomous command-line problem-solving in a live terminal sandbox with programmatic verification suites.

$\bullet$ \emph{Search and Information-Seeking agents}: We evaluate on GAIA~\citep{mialon2023gaia} (and its text-only search split, GAIA-Search), which tests real-world assistant questions requiring multi-step web retrieval, evidence synthesis, and tool-assisted reasoning.

\subsubsection{Comparison Models}

To comprehensively evaluate both the pre-trained and post-trained versions of YuLan-Hybrid, we select representative open-weight models from the Qwen3 family~\citep{yang2025qwen3technicalreport} as baselines, spanning dense and Mixture-of-Experts (MoE) architectures across comparable parameter scales:

$\bullet$ \emph{Qwen3-8B-Base}: A dense 8B-parameter pre-trained base model from the Qwen3 series, serving as a direct base-model baseline for evaluating general capabilities in Section~\ref{sec:base_model_evaluation}.

$\bullet$ \emph{Qwen3-8B}: The post-trained dense 8B-parameter model from the Qwen3 series, used as a dense baseline for evaluating long-context retrieval in non-thinking mode in Section~\ref{sec:base_model_evaluation} and end-to-end agentic capabilities in Section~\ref{sec:overall_performance}.

$\bullet$ \emph{Qwen3-4B}~\citep{qwen2025qwen34b}: A compact post-trained dense 4B-parameter model from the Qwen3 series, serving as a lightweight dense baseline for evaluating long-context retrieval in non-thinking mode in Section~\ref{sec:base_model_evaluation}.

$\bullet$ \emph{Qwen3-4B-Instruct-2507}: A compact 4B-parameter instruction-tuned model from the updated Qwen3-2507 release, serving as a lightweight dense baseline for evaluating general capabilities in Section~\ref{sec:base_model_evaluation}.

$\bullet$ \emph{Qwen3-30B-A3B-Instruct-2507}: A sparse MoE instruction-tuned model with 30B total parameters and 3B activated parameters per token. It provides a strong, compute-comparable MoE baseline against YuLan-Hybrid (2B activated parameters) across both base-model and post-training evaluations.

To comprehensively compare the performance of different LLMs, we employ diverse evaluation settings and design specific methods for guaranteeing the fairness and efficiency via Opencompass framework~\citep{2023opencompass}.

\subsection{Evaluation on Base Models}
\label{sec:base_model_evaluation}

We evaluate YuLan-Hybrid before and after QSA conversion to 
examine the general capabilities acquired during continual 
pre-training and the impact of sparse attention conversion. 
Specifically, we denote the checkpoint obtained after completing 
512K context extension as \textbf{YuLan-Hybrid-GQA-Base}, 
and the checkpoint obtained after QSA conversion as 
\textbf{YuLan-Hybrid-QSA-Base}. Despite the limited training-token 
budget and substantial architectural transformations involved in 
our pre-training process, YuLan-Hybrid demonstrates competitive 
performance across a diverse set of general benchmarks. 
Furthermore, QSA conversion largely preserves its general 
capabilities while improving performance on several coding 
and reasoning tasks, as well as long-context retrieval at 
the evaluated input lengths.

\subsubsection{General Benchmarks}
We evaluate both base models on a diverse set of benchmarks 
covering mathematical reasoning, code generation and understanding, 
knowledge and reasoning, and reading comprehension and question 
answering. For comparison, we select Qwen3-8B-Base and two 
instruction-tuned Qwen3 models from the 2507 release as baselines. 
The baseline results are collected from the Qwen3 technical 
report~\citep{yang2025qwen3technicalreport}, official model cards, and publicly available 
evaluations.

As shown in Table~\ref{tab:base_model_results}, with only 2B 
activated parameters per token, YuLan-Hybrid-GQA-Base demonstrates 
strong performance on mathematical reasoning and code generation, 
outperforming Qwen3-8B-Base on GSM8K, MATH-500, and EvalPlus. 
It also achieves competitive performance on MMLU-Pro and 
several question-answering benchmarks, although gaps remain 
in multilingual code generation, knowledge-intensive tasks, 
and commonsense reasoning.

After the QSA conversion stage, YuLan-Hybrid improves on nine of the thirteen evaluated benchmarks. In particular, its scores on MultiPL-E, CRUX-O, and BBH increase by 7.43, 17.00, and 3.10 percentage points, respectively. The model also achieves consistent improvements on ARC-Challenge, ARC-Easy, PIQA, and HellaSwag, while exhibiting a moderate decrease on OpenBookQA. Performance on mathematical reasoning and knowledge-intensive 
tasks remains largely stable. Overall, these results suggest 
that converting the remaining GQA layers to QSA largely preserves 
the general capabilities acquired during continual pre-training, 
while further enhancing performance on several coding and 
reasoning tasks.

\begin{table}[!htb]
\centering
\small
\setlength{\tabcolsep}{5pt}
\caption{Evaluation of YuLan-Hybrid before and after QSA 
conversion on general benchmarks (all scores in \%). 
Bold indicates the better result between the two 
YuLan-Hybrid checkpoints.}
\label{tab:base_model_results}
\begin{tabular}{@{}lccccc@{}}
\toprule

\multirow{2}{*}{\textbf{Benchmark}}
& \multicolumn{2}{c}{\textbf{YuLan-Hybrid}}
& \multicolumn{3}{c}{\textbf{Qwen3}} \\

\cmidrule(lr){2-3}
\cmidrule(lr){4-6}

& \textbf{GQA-Base}
& \textbf{QSA-Base}
& \textbf{8B-Base}
& \makecell[c]{\textbf{4B-}\\\textbf{Instruct}}
& \makecell[c]{\textbf{30B-A3B-}\\\textbf{Instruct}} \\

\midrule

Total parameters
& 34B & 34B & 8B & 4B & 30B \\

Activated parameters
& 2B & 2B & 8B & 4B & 3B \\

\midrule
\multicolumn{6}{@{}l}{\emph{Math}} \\

GSM8K
& \textbf{93.93}
& 93.86
& 89.84
& \href{https://arxiv.org/abs/2510.16045}{89.69}
& \href{https://arxiv.org/abs/2512.15745}{96.36} \\

MATH-500
& 92.40
& \textbf{93.00}
& \href{https://arxiv.org/abs/2603.22352}{73.00}
& \href{https://arxiv.org/abs/2512.07461}{93.40}
& \href{https://openrouter.ai/qwen/qwen3-30b-a3b-instruct-2507}{97.50} \\

\midrule
\multicolumn{6}{@{}l}{\emph{Code}} \\

EvalPlus
& \textbf{84.65}
& 84.54
& 67.65
& \href{https://arxiv.org/abs/2602.15449}{69.22}
& \href{https://arxiv.org/abs/2512.15745}{86.60} \\

MultiPL-E
& 43.72
& \textbf{51.15}
& 58.75
& 76.80
& 83.80 \\

CRUX-O
& 33.00
& \textbf{50.00}
& 62.00
& \href{https://arxiv.org/abs/2602.15449}{77.75}
& \href{https://arxiv.org/abs/2512.15745}{86.75} \\

\midrule
\multicolumn{6}{@{}l}{\emph{Knowledge \& Reasoning}} \\

BBH
& 66.99
& \textbf{70.09}
& 78.40
& \href{https://arxiv.org/abs/2605.22873}{82.93}
& \href{https://arxiv.org/abs/2512.15745}{85.54} \\

MMLU
& 68.39
& \textbf{68.64}
& 76.89
& \href{https://arxiv.org/abs/2510.16045}{72.45}
& \href{https://arxiv.org/abs/2512.15745}{87.13} \\

MMLU-Pro
& \textbf{61.07}
& 60.88
& 56.73
& 69.60
& 78.40 \\

\midrule
\multicolumn{6}{@{}l}{\emph{Reading \& QA}} \\

ARC-Challenge
& 76.61
& \textbf{77.97}
& \href{https://huggingface.co/mkd-hossain/Keural-Cortex-8B-SFT}{57.25}
& \href{https://huggingface.co/DreamFast/Qwen3-4B-2507-Instruct-Uncensored-HauhauCS-Aggressive-Safetensor-Benchmark}{55.63}
& \href{https://huggingface.co/SamsungSAILMontreal/Qwen3-30B-A3B-Instruct-2507-REAM}{60.70} \\

ARC-Easy
& 86.24
& \textbf{86.42}
& \href{https://huggingface.co/mkd-hossain/Keural-Cortex-8B-SFT}{80.09}
& \href{https://arxiv.org/abs/2603.17946}{83.12}
& \href{https://huggingface.co/SamsungSAILMontreal/Qwen3-30B-A3B-Instruct-2507-REAM}{85.10} \\

OpenBookQA
& \textbf{71.60}
& 69.20
& \href{https://huggingface.co/mkd-hossain/Keural-Cortex-8B-SFT}{41.00}
& \href{https://arxiv.org/abs/2603.17946}{32.00}
& \href{https://huggingface.co/SamsungSAILMontreal/Qwen3-30B-A3B-Instruct-2507-REAM}{32.40} \\

PIQA
& 74.54
& \textbf{74.81}
& \href{https://huggingface.co/mkd-hossain/Keural-Cortex-8B-SFT}{79.27}
& \href{https://huggingface.co/DreamFast/Qwen3-4B-2507-Instruct-Uncensored-HauhauCS-Aggressive-Safetensor-Benchmark}{76.06}
& \href{https://huggingface.co/intel-ai/Qwen3-30B-A3B-Instruct-2507-MXFP8-FP8ATTN-CT-AutoRound}{80.52} \\

HellaSwag
& 60.74
& \textbf{62.39}
& \href{https://huggingface.co/mkd-hossain/Keural-Cortex-8B-SFT}{78.59}
& \href{https://huggingface.co/DreamFast/Qwen3-4B-2507-Instruct-Uncensored-HauhauCS-Aggressive-Safetensor-Benchmark}{52.63}
& \href{https://huggingface.co/intel-ai/Qwen3-30B-A3B-Instruct-2507-MXFP8-FP8ATTN-CT-AutoRound}{61.19} \\

\bottomrule
\end{tabular}
\end{table}

\subsubsection{Long-Context Retrieval}
A key design goal of YuLan-Hybrid is to support longer contexts 
without compromising the model's ability to retrieve relevant 
information. We evaluate retrieval accuracy on RULER across 
input lengths ranging from 4K to 128K tokens, examining the 
effectiveness of progressive context extension and subsequent 
QSA conversion (Table~\ref{tab:ruler-stages} and Figure~\ref{fig:long-context-eval}a).

Extending the training context from 32K to 128K tokens 
substantially improves retrieval accuracy across all shared 
evaluation lengths, with the gap widening from 3.70 points 
on 4K inputs to 24.63 points on 32K inputs. Further extending 
the training context to 512K tokens largely preserves retrieval 
accuracy on inputs ranging from 4K to 32K tokens, while further 
improving retrieval accuracy on 64K and 128K inputs.

Starting from YuLan-Hybrid-GQA-Base, we further examine whether 
converting the remaining GQA layers to QSA affects retrieval 
accuracy (Section~\ref{sec:qsa}). YuLan-Hybrid-QSA-Base consistently 
outperforms its GQA counterpart across all six evaluation lengths, 
with improvements ranging from 0.21 to 2.26 percentage points 
and an average score increase from 77.56\% to 78.85\%. 
While performance gaps remain compared with the Qwen3 baselines, 
these results indicate that QSA conversion preserves and further 
improves retrieval accuracy at all evaluated input lengths.

\begin{table}[!htb]
\centering
\small
\caption{Mean RULER scores (\%) by input length during progressive context extension and QSA conversion. Bold indicates an improvement of YuLan-Hybrid-QSA-Base over 
YuLan-Hybrid-GQA-Base at the corresponding input length. A dash indicates an unreported score.}
\label{tab:ruler-stages}
\setlength{\tabcolsep}{5pt}
\begin{tabular}{@{}lrrrrrr@{}}
\toprule

\multirow{2}{*}{\textbf{Model}}
& \multicolumn{6}{c}{\textbf{RULER}} \\

\cmidrule(lr){2-7}

& \textbf{4K}
& \textbf{8K}
& \textbf{16K}
& \textbf{32K}
& \textbf{64K}
& \textbf{128K} \\

\midrule
\multicolumn{7}{@{}l}{\emph{Context extension}} \\

YuLan-Mini
& 86.98 & 76.42 & 70.18 & -- & -- & -- \\

YuLan-Hybrid, 32K context
& 83.96 & 75.91 & 68.68 & 55.26 & -- & -- \\

YuLan-Hybrid, 128K context
& 87.66 & 86.47 & 83.70 & 79.89 & 68.46 & 56.58 \\

\midrule
\multicolumn{7}{@{}l}{\emph{QSA conversion}} \\

YuLan-Hybrid-GQA-Base
& 87.34 & 84.82 & 81.89 & 78.16 & 70.96 & 62.20 \\

YuLan-Hybrid-QSA-Base
& \textbf{89.51} & \textbf{86.65} & \textbf{84.15}
& \textbf{78.87} & \textbf{71.17} & \textbf{62.75} \\

\addlinespace[2pt]

Qwen3-8B (Non-thinking)
& 96.30 & 96.00 & 91.80 & 91.20 & 82.10 & 77.40 \\

Qwen3-4B (Non-thinking)
& 95.10 & 93.60 & 91.00 & 87.80 & 77.80 & 66.00 \\

\href{https://huggingface.co/Qwen/Qwen3-30B-A3B-Instruct-2507}
{Qwen3-30B-A3B-Instruct}
& 98.00 & 96.70 & 96.90 & 97.20 & 93.40 & 89.10 \\

\bottomrule
\end{tabular}
\end{table}

\subsubsection{Inference Efficiency Gain of QSA}
\label{sec:inference-performance}

In YuLan-Hybrid, sparse attention reduces the number of tokens each query attends to, but selecting the relevant blocks also adds overhead. To assess when these savings translate into faster inference, we benchmarked two model variants that share the same 49 GDN layers, with the remaining seven layers using GQA in the baseline and QSA in the sparse variant, across input lengths from 4K to 512K tokens on NVIDIA H20 GPUs and two NVIDIA A800 GPUs (TP~2). We report prefill speedup as the input-throughput ratio (tokens/s, QSA/GQA) and decoding speedup as the latency ratio (mean time per output token, GQA/QSA).

\begin{figure}[t]
    \centering
    \includegraphics[width=\linewidth]{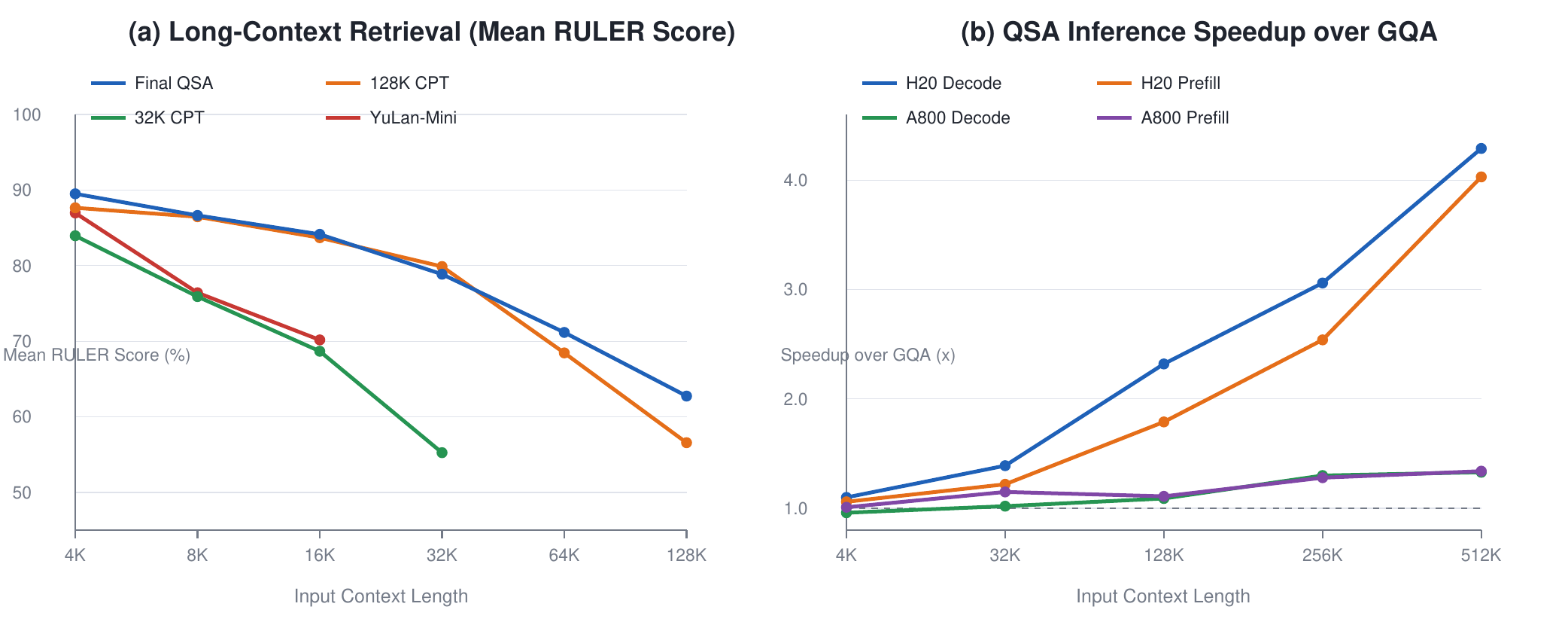}
    \caption{Long-context retrieval and inference efficiency. (a)~Mean RULER accuracy across input lengths from 4K to 128K tokens, showing gains from context extension and retrieval preservation after joint QSA training. (b)~Prefill throughput and decode latency speedups of QSA over GQA across input lengths up to 512K tokens on NVIDIA H20 GPUs and two NVIDIA A800 GPUs (TP~2).}
    \label{fig:long-context-eval}
\end{figure}

The QSA variant achieved higher prefill throughput than the GQA baseline at every tested input length on both platforms (Table~\ref{tab:qsa-speed} and Figure~\ref{fig:long-context-eval}b). On H20 with eight concurrent requests, decoding speedup grew from $1.10\times$ at 4K tokens to $2.32\times$ at 128K tokens, cutting mean time per output token from 57.0 to 24.6~ms. At 512K tokens with two concurrent requests, QSA reached speedups of $4.03\times$ in prefill and $4.29\times$ in decoding. On two A800 GPUs (which compare two end-to-end serving deployments; see Table~\ref{tab:qsa-speed}), QSA decoding was slightly slower at 4K tokens ($0.96\times$) and scaled to $1.30\times$ at 256K tokens and $1.33\times$ at 512K tokens ($1.34\times$ in prefill).

Beyond isolating the seven QSA layers against GQA, we also evaluated the combined serving speedup of the final hybrid architecture (49 GDN and 7 QSA layers) over full-attention models on four NVIDIA A800 GPUs under a unified vLLM~0.30.0 stack (BF16, TP~4, 256 output tokens per request, prefix caching disabled; Figure~\ref{fig:hero}b). From 4K to 512K input tokens (concurrency 8 for 4K--128K inputs, 4 at 256K tokens, and 2 at 512K tokens), we compared the final YuLan-Hybrid checkpoint against Qwen3-30B-A3B-Instruct-2507 and an iso-architecture 56-layer full-GQA YuLan-MoE baseline (dummy weights). At 4K tokens, hybrid overhead leaves end-to-end total throughput below both full-attention baselines ($0.80\times$), but YuLan-Hybrid surpasses both by 32K tokens ($1.33\times$ over Qwen3-30B-A3B and $1.09\times$ over full-GQA) and widens its lead as context grows. At 256K tokens, end-to-end throughput reaches $4.71\times$ Qwen3-30B-A3B ($4.63\times$ in prefill, $4.70\times$ in decode) and $3.11\times$ full-GQA ($3.02\times$ in prefill, $3.14\times$ in decode). At 512K tokens, YuLan-Hybrid achieves $4.21\times$ the throughput of full-GQA ($4.22\times$ in prefill, $4.17\times$ in decode) and $6.57\times$ that of Qwen3-30B-A3B extended via YaRN scaling ($6.64\times$ in prefill, $6.38\times$ in decode), while supporting $5.8\times\sim7.0\times$ higher maximum KV-cache concurrency at 512K tokens (27.25 concurrent requests vs.\ 3.89 for full-GQA and 4.66 for Qwen3-30B-A3B).

\begin{table}[!htb]
\centering
\small
\setlength{\tabcolsep}{5.5pt}
\renewcommand{\arraystretch}{1.12}
\caption{Inference speedup of QSA over GQA by input length.}
\label{tab:qsa-speed}
\begin{tabular}{@{}llrrrrr@{}}
\toprule
& & \multicolumn{5}{c}{\textbf{Input length}} \\
\cmidrule(lr){3-7}
\textbf{GPU setup} & \textbf{Phase} & \textbf{4K} & \textbf{32K} & \textbf{128K} & \textbf{256K} & \textbf{512K} \\
\midrule
\textbf{H20}        & Prefill & 1.06 & 1.22 & 1.79 & 2.54 & 4.03 \\
                     & Decode  & 1.10 & 1.39 & 2.32 & 3.06 & 4.29 \\
\addlinespace[3pt]
\textbf{A800 (TP 2)} & Prefill & 1.01 & 1.15 & 1.11 & 1.28 & 1.34 \\
                      & Decode  & 0.96 & 1.02 & 1.09 & 1.30 & 1.33 \\
\bottomrule
\end{tabular}
\vspace{3pt}
\parbox{\linewidth}{\footnotesize
\emph{Notes:} Prefill ratios compare throughput (QSA/GQA), while decode ratios compare mean time per output token (GQA/QSA); values above one favor QSA. All runs used eight concurrent requests except H20 runs at 256K tokens (four) and both platforms at 512K tokens (two). H20 runs up to 256K tokens used TP~1 (no tensor parallelism). The A800 rows compare two end-to-end deployments across vLLM versions (GQA on vLLM~0.18.1 vs.\ QSA on vLLM~0.30.0), using a random-indexer QSA build for 4K$\sim$256K inputs and the final trained QSA checkpoint at 512K tokens (523,776 input tokens).}
\end{table}

\subsection{Evaluation on Post-training}
\label{sec:post_training_evaluation}

Due to limited computational resources, we perform only lightweight supervised fine-tuning (SFT) on YuLan-Hybrid, although our preliminary experiments suggest considerable potential for further performance improvements through more advanced post-training approaches, such as reinforcement learning (RL)\footnote{For instance, we find that rejection sampling fine-tuning can improve the model's AIME score to 80\%.}.  We also explore model merging as a computationally efficient approach to enhancing specialized capabilities. In the following, we first describe the SFT process and then present the corresponding evaluation results.

\subsubsection{SFT and Model Merging}
\label{sec:sft_and_merging}

To strengthen specialized capabilities, we conduct expert SFT on domain-specific instruction data targeting function calling, tool utilization, autonomous task execution, software engineering, and complex agentic problem-solving. Table~\ref{tab:expert_sft_data} summarizes the composition and statistics of the training datasets used in this stage. As shown in Table~\ref{tab:expert_sft_results}, specialized supervision yields consistent gains across all five representative agentic benchmarks, confirming that targeted SFT effectively enhances tool utilization and multi-step agentic problem-solving.

\begin{table}[t]
\centering
\footnotesize
\setlength{\tabcolsep}{6pt}
\renewcommand{\arraystretch}{0.92}
\setlength{\aboverulesep}{2pt}
\setlength{\belowrulesep}{2pt}
\caption{Overview of the instruction datasets used for domain-specific expert models.}
\label{tab:expert_sft_data}
\begin{tabular}{@{}lll@{}}
\toprule
\textbf{Domain} & \textbf{Dataset} & \textbf{\# Samples} \\
\midrule
\textbf{Math}
    & \href{https://huggingface.co/datasets/OpenDataArena/ODA-Math-460k}{ODA-Math-460k}~\citep{opendataarena_odamath_2025} & 0.9K \\
    & \href{https://huggingface.co/datasets/davincimath/davinci-math}{daVinci-Math}~\citep{davinci_math_2026} & 0.6K \\
\addlinespace[3pt]
\textbf{Code}
    & \href{https://huggingface.co/datasets/nvidia/OpenCodeInstruct}{OpenCodeInstruct}~\citep{ahmad2025opencodeinstruct} & 2.2k \\
    & 
    \href{https://huggingface.co/datasets/open-r1/codeforces}
    {Codeforces} ~\citep{penedo2025codeforces}& 0.9k \\
    & \href{https://huggingface.co/datasets/deepmind/code_contests}
    {CodeContests}~\citep{li2022competition}& 0.9k \\
\addlinespace[3pt]
\textbf{General-Agent}
    & \href{https://huggingface.co/datasets/XXHStudyHard/EnvScaler-SFT-Traj-9K}{EnvScaler-SFT-Traj-9K}~\citep{song-etal-2026-envscaler} & 19K \\
    & \href{https://huggingface.co/datasets/RUC-AIBOX/ClawGym-Trajectory}{ClawGym-Trajectory}~\citep{bai2026clawgym} & 5.5k \\
    & \href{https://huggingface.co/datasets/LARK-Lab/EnvFactory-SFT-ALL}{EnvFactory-SFT-ALL}~\citep{xu2026envfactory} & 10k \\
    & \href{https://huggingface.co/datasets/Nanbeige/ToolMind}{ToolMind}~\citep{yang2025toolmind} & 44k \\
\addlinespace[3pt]
\textbf{Code-Agent}
    & \href{https://huggingface.co/datasets/allenai/tmax-sft}{Tmax-SFT}~\citep{tmax} & 5.7k \\
    & \href{https://huggingface.co/datasets/nvidia/Open-SWE-Traces}{Open-SWE-Traces}~\citep{open_swe_traces} & 34.8k \\
    & \href{https://huggingface.co/datasets/microsoft/Orchard}{Orchard}~\citep{orchard} & 62.4k \\
    & \href{https://huggingface.co/datasets/Self-Improving-Coding-Agents/SI2CA-Training-Trajectories}{SI2CA-Training-Trajectories}~\citep{si2ca} & 15.3k \\
\addlinespace[3pt]
\textbf{Search-Agent}
    & \href{https://huggingface.co/datasets/simplex-ai-inc/LiteResearcher-SFT-Data}{LiteResearcher-SFT-Data}~\citep{qu2026literesearcher} & 21K \\
    & \href{https://huggingface.co/datasets/OpenResearcher/OpenResearcher-Dataset}{OpenResearcher-Dataset}~\citep{li2026openresearcher} & 1.6K \\
    & \href{https://huggingface.co/datasets/NextTokenAI/NextSearch-1-Trajectories}{NextSearch-1-Trajectories} (Apache)~\citep{nextsearch1} & 0.9K \\

\bottomrule
\end{tabular}
\end{table}

\begin{table}[t]
\centering
\small
\caption{Performance comparison before and after domain-specific SFT. $\Delta$ denotes the absolute improvement in percentage points.}
\label{tab:expert_sft_results}
\begin{tabular}{lccc}
\toprule
\textbf{Benchmark} & \textbf{Before SFT} & \textbf{Expert SFT} & \textbf{$\Delta$} \\
\midrule
BFCL v4             & 46.65 & \textbf{51.63} & +4.98  \\
Pinchbench          & 23.70 & \textbf{51.61} & +27.91 \\
Terminal-Bench 2.1  & 10.11 & \textbf{11.24} & +1.13  \\
SWE-bench Verified  & 37.50 & \textbf{42.50} & +5.00  \\
GAIA                & 52.00 & \textbf{66.00} & +14.00 \\
\bottomrule
\end{tabular}
\end{table}

While expert SFT substantially boosts specialized capabilities, integrating these gains into a single general-purpose model without degrading performance in other domains remains challenging. To navigate this trade-off, we apply linear parameter merging across six checkpoints: the reference base model ({Base}) and five domain-specific Expert SFT models ({Math}, {Code}, {General-Agent}, {Code-Agent}, and {Search-Agent}). We evaluate three merging configurations---{Expert-Heavy}, {Balanced}, and {Base-Anchored}---whose mixing coefficients are summarized in Table~\ref{tab:merge_weights}. As shown in Table~\ref{tab:model_merging}, increasing the Base weight while moderating the Math and Code expert weights steadily improves overall performance, raising the mean score from 53.55\% (Expert-Heavy) to 55.04\% (Balanced) and 56.33\% (Base-Anchored). We therefore select Base-Anchored as the final configuration.

\begin{table}[t]
\centering
\small
\caption{Linear merging weights across the reference Base model and five expert checkpoints for the three merging configurations.}
\label{tab:merge_weights}
\begin{tabular}{lccc}
\toprule
\textbf{Checkpoint} & \textbf{Expert-Heavy} & \textbf{Balanced} & \textbf{Base-Anchored} \\
\midrule
Base          & 0.20 & 0.30 & 0.35 \\
Math          & 0.20 & 0.14 & 0.12 \\
Code          & 0.10 & 0.10 & 0.05 \\
General-Agent & 0.17 & 0.16 & 0.16 \\
Code-Agent    & 0.17 & 0.16 & 0.16 \\
Search-Agent  & 0.16 & 0.14 & 0.16 \\
\midrule
\textbf{Total} & 1.00 & 1.00 & 1.00 \\
\bottomrule
\end{tabular}
\end{table}

\begin{table}[t]
\centering
\small
\caption{Domain-averaged evaluation of different model merging configurations (all scores in \%). Bold indicates the best result in each row. Overall Mean is computed as the macro-average across the four domains. Base-Anchored is selected as the final configuration.}
\label{tab:model_merging}
\begin{tabular}{lccc}
\toprule
\textbf{Domain} & \textbf{Expert-Heavy} & \textbf{Balanced} & \textbf{Base-Anchored} \\
\midrule
Mathematical Reasoning             & 76.05 & 76.74          & \textbf{77.23} \\
Code Generation                    & 40.63 & \textbf{44.79} & 43.89          \\
Instruction Following              & 63.61 & 65.08          & \textbf{65.80} \\
Tool Use and Agentic Capabilities  & 45.40 & 45.96          & \textbf{48.94} \\
\midrule
\textbf{Mean}                      & 56.42 & 58.14          & \textbf{58.96} \\
\bottomrule
\end{tabular}
\end{table}

\subsubsection{Evaluation Performance}
\label{sec:overall_performance}

We compare the final \textbf{YuLan-Hybrid-Instruct} model against two open-source baselines, Qwen3-8B and Qwen3-30B-A3B-Instruct-2507, across three core agentic domains: general tool use and interaction, coding and terminal execution, and information-seeking search. Table~\ref{tab:main_results} presents the evaluation results. We additionally report BigCodeBench~\citep{zhuo2025bigcodebench} and LiveCodeBench~\citep{jain2025livecodebench} in this table.

\begin{table}[t]
\centering
\small
\caption{Evaluation of YuLan-Hybrid-Instruct against representative open-source models across post-training and agentic benchmarks (all scores in \%). Bold indicates the best result in each row.}
\label{tab:main_results}
\begin{tabular}{lccc}
\toprule
\textbf{Benchmark} & \textbf{YuLan-Hybrid-Instruct} & \textbf{Qwen3-8B} & \textbf{Qwen3-30B-A3B-Instruct-2507} \\
\midrule
\multicolumn{4}{l}{\textbf{Mathematical Reasoning}} \\
\quad AIME 2024 (avg@8)   & 71.67          & \textbf{80.00} & 76.25          \\
\quad AIME 2025 (avg@8)   & 65.83          & \textbf{72.92} & 59.17          \\
\midrule
\multicolumn{4}{l}{\textbf{Code Generation}} \\
\quad BigCodeBench (Full) & 41.84          & 42.70          & \textbf{44.56} \\
\quad BigCodeBench (Hard) & \textbf{22.97} & 14.90          & 22.30          \\
\quad LiveCodeBench       & \textbf{66.86} & 52.00          & 42.29          \\
\midrule
\multicolumn{4}{l}{\textbf{Instruction Following}} \\
\quad IFBench             & \textbf{51.00} & 36.67          & 30.67          \\
\midrule
\multicolumn{4}{l}{\textbf{General \& Tool-Use Agent}} \\
\quad BFCL v4             & \textbf{53.48} & 42.57          & 41.39          \\
\quad Pinchbench          & \textbf{56.87} & 52.32          & 51.14          \\
\quad $\tau^2$-Bench      & \textbf{60.27} & 27.47          & 28.76          \\
\quad Claw-Gym            & 37.39          & 35.02          & \textbf{45.11} \\
\midrule
\multicolumn{4}{l}{\textbf{Coding \& Terminal Agent}} \\
\quad SWE-bench Verified  & \textbf{43.20} & 9.80           & 17.60          \\
\quad Terminal-Bench 2.1  & \textbf{11.24} & 4.49           & 4.49           \\
\midrule
\multicolumn{4}{l}{\textbf{Search \& Information-Seeking Agent}} \\
\quad GAIA-Search         & \textbf{71.84} & 35.92          & 36.89          \\
\bottomrule
\end{tabular}
\end{table}

\paragraph{General and Tool-Use Capabilities}
YuLan-Hybrid-Instruct demonstrates strong proficiency in function calling and multi-turn tool interaction, outperforming both baselines on BFCL v4, Pinchbench, and $\tau^2$-Bench. In particular, it more than doubles the scores of both Qwen3 models on $\tau^2$-Bench, reflecting reliable state tracking and policy adherence in interactive environments. On Claw-Gym, it surpasses Qwen3-8B while trailing the larger Qwen3-30B-A3B-Instruct-2507.

\paragraph{Coding and Terminal Execution}
Although the absolute scores remain relatively low, YuLan-Hybrid-Instruct substantially outperforms the selected baselines on these tasks: it achieves more than double the resolution rate of Qwen3-30B-A3B-Instruct-2507 on SWE-bench Verified and a wide margin on Terminal-Bench 2.1, consistent with the benefits of repository-level pre-training and Code-Agent supervision.

\paragraph{Search and Information-Seeking}
On GAIA-Search, YuLan-Hybrid-Instruct approximately doubles the performance of both baselines. Overall, it outperforms the selected baselines on six of the seven evaluated agentic benchmarks, with particularly pronounced relative gains in tool interaction, coding, terminal execution, and information seeking.

Note that these improvements are limited to the selected benchmarks; since our model does not undergo sufficient post-training, its limits in practical use have not been  evaluated. 

\section{Conclusion}

In this report, we have presented YuLan-Hybrid, a 34B-A2B MoE language model that integrates linear and sparse attention mechanisms and supports context lengths of up to 512K tokens. Starting from our previously developed YuLan-Mini, we progressively transformed the original dense architecture into a hybrid MoE model through GDN conversion, MoE upcycling, and QSA conversion. Alongside architectural development, we conducted extensive data curation and designed a progressive data curriculum to gradually develop the model's capabilities, from general language understanding to more complex agentic tasks. We also explored various training strategies to facilitate architectural conversion, stabilize continued pre-training, and extend the context length. At the infrastructure level, we undertook substantial engineering efforts to improve computational efficiency, optimize inter-device communication, reduce synchronization overhead, and accelerate the overall training process. 
Overall, this report documents our attempts in LLM pre-training, encompassing architecture design, data curation, curriculum development, training strategies, and infrastructure optimization. We hope that the practical experiences and technical insights shared in this report will provide useful guidance for research laboratories seeking to conduct LLM pre-training under constrained computational resources. We acknowledge that YuLan-Hybrid-Instruct still lags behind some recent open-weight models of comparable scale in overall performance. Nevertheless, it represents an efficient extension of YuLan-Mini, demonstrating the potential of our approach to scale model capacity under tight computational constraints.

Note that YuLan-Mini was itself pre-trained from scratch by our team in 2024 using only 1T tokens. Although starting from YuLan-Mini may not yield the best possible performance compared with leveraging stronger pre-trained models, we deliberately adopt this approach to ensure that the entire model development process remains grounded in our own pre-training efforts. More importantly, our goal is to explore how far model capabilities can be pushed under extremely constrained data and computational budgets, while maintaining full ownership of the training process from initialization to the final model. Our exploration of LLM pre-training at the research laboratory level will continue, and we also view this training process as a way to train our students in research groups, allowing them to gain first-hand experience and collaborate with each other to complete the LLM pre-training project.

When evaluating the research progress on LLM pre-training, we observe a substantial gap between academia and industry. This bottleneck is mainly attributed to computational resources and engineering staff. The same gap can also be seen among industry companies themselves, where some leading companies hold a clear compute advantage. We believe it remains important to have access to recent progress in pre-training techniques within research, because if you do not understand how a model was built, you will never understand this complex system. In particular, it would lead to monopolization when core techniques of LLM pre-training are concentrated in only a few companies. It is therefore important that more researchers be aware of this and seek opportunities to get involved in LLM pre-training—whether by familiarizing themselves with these techniques or by actually inventing new and improved ones.

\definecolor{rolecolor}{HTML}{1F4E79} %

\clearpage
\section*{Contributors}
\label{app:contributors}

\noindent We gratefully acknowledge all team members who contributed to this project.
Correspondence to Yiwen~Hu~(\email{huyiwenwen@foxmail.com})
and Wayne~Xin~Zhao~(\email{batmanfly@gmail.com}).

\vspace{1.2em}

\newcommand{\roletitle}[1]{%
  \textbf{\color{rolecolor}#1}\par
  \vspace{0.25em}
  {\color{rolecolor!30}\hrule height 0.6pt}
  \vspace{0.5em}
}

\begingroup
\small
\setlength{\parindent}{0pt}
\setlength{\parskip}{0.25em}

\begin{minipage}[t]{0.23\textwidth}
  \roletitle{Project Leads}
  Yiwen Hu \\
  Yanzipeng Gao \\
  Zhihao Lv
\end{minipage}\hfill
\begin{minipage}[t]{0.23\textwidth}
  \roletitle{Core Contributors}
  Jiapeng Wang \\
  Zian Liu \\
  Zican Dong \\
  Xi Chen \\
  Wenyang Luo \\
  Shuang Sun \\
  Jie Chen
\end{minipage}\hfill
\begin{minipage}[t]{0.23\textwidth}
  \roletitle{Architecture}
  Yiwen Hu \\
  Yanzipeng Gao \\
  Zican Dong \\
  Zian Liu \\
  Peiyu Liu \\
  Chunxuan Xia
\end{minipage}\hfill
\begin{minipage}[t]{0.23\textwidth}
  \roletitle{Training \& Infra}
  Yiwen Hu \\
  Yanzipeng Gao \\
  Xi Chen \\
  Zian Liu \\
  Zican Dong \\
  Chunxuan Xia
\end{minipage}

\vspace{2.2em}

\begin{minipage}[t]{0.23\textwidth}
  \roletitle{Data}
  Zhihao Lv \\
  Wenyang Luo \\
  Shuang Sun \\
  Jie Chen \\
  Fei Bai \\
  Jiapeng Wang \\
  Tianhao Cheng \\
  Congda Xiao \\
  Chenhao Wu \\
  Xufang Luo \\
  Xingguang Wei
\end{minipage}\hfill
\begin{minipage}[t]{0.23\textwidth}
  \roletitle{Post-training}
  Zhihao Lv \\
  Yongxiang Ma \\
  Zitao Su \\
  Jiahui Xu \\
  Yujie Zhen \\
  Lishen Huang \\
  Shiyi Xu \\
  Congda Xiao \\
  Fanzhe Meng \\
  Zhipeng Chen %
\end{minipage}\hfill
\begin{minipage}[t]{0.23\textwidth}
  \roletitle{Ascend Support}
  Jingyuan Zou \\
  Pengfei Li \\
  Yuhan Liu \\
  Chuansai Zhou \\
  Zhiyuan Huang
\end{minipage}\hfill
\begin{minipage}[t]{0.23\textwidth}
  \roletitle{Supervisors}
  Wayne Xin Zhao \\
  Shuo Wang \\
  Yang Wang \\
  Hongyu Lu \\
  Baochuan Yang \\
  Ben Feng \\
  Ji-Rong Wen
\end{minipage}

\endgroup

\section*{Acknowledgments}
We thank our partners for providing funding and resources for this work. 
We also sincerely thank Changxin Tian, Huatong Song, Tian Xie, Kairong Luo, and other contributors for their valuable suggestions and contributions to
this project.
We are also grateful to those who make excellent LLM training and inference work open-source, which has been of great help to this work. We continue to welcome compute support through various channels, as such support is key for research laboratories at universities.

\bibliographystyle{plainnat}
\footnotesize
\bibliography{references.bib}
\normalsize
\balance

\clearpage
\appendix
\section{Appendix}

\subsection{Architecture Details}
\label{app:architecture}

YuLan-Hybrid combines linear attention, sparse attention, and fine-grained MoE across a 56-layer backbone derived from YuLan-Mini. Table~\ref{tab:app-arch-specs} provides the full architectural specification, complementing Table~\ref{tab:model_config} in the main text. Relative to a standard MoE Transformer, the released 34B-A2B model rests on three structural choices: (1)~layers 1$\sim$2 retain dense feed-forward networks (FFNs) for early representation stability, whereas layers 3$\sim$56 use fine-grained MoE with top-4 routing and one gated shared expert; (2)~seven non-uniformly selected layers adopt Qwen Sparse Attention (QSA)~\citep{qiu-arxiv-2026-Design}, while the remaining 49 layers use Gated Delta Networks (GDN)~\citep{yang2025gateddelta}; and (3)~from 32K-context continued pre-training onward, the entire 56-layer backbone operates without positional embeddings (NoPE), applying partial RoPE only inside the QSA sparse block indexer.

\begin{table}[h]
\centering
\footnotesize
\setlength{\tabcolsep}{4.5pt}
\renewcommand{\arraystretch}{1.14}
\caption{Detailed architectural specification of the final YuLan-Hybrid (34B-A2B) model.}
\label{tab:app-arch-specs}
\begin{tabularx}{\textwidth}{@{}lX@{}}
\toprule
\textbf{Component} & \textbf{Specification} \\
\midrule
Backbone depth & 56 layers (layers 1$\sim$2 dense FFN; layers 3$\sim$56 MoE) \\
Hidden dim / vocab & $d_{\mathrm{model}} = 2048$; vocabulary 99,000 \\
Attention layers (7, QSA) & \{13, 21, 22, 24, 47, 49, 50\}; 32Q/8KV ($d_h = 64$), QKV bias, GatedAttn \\
QSA sparse indexer & 4 Q / 1 KV heads ($d_{\mathrm{I}} = 128$), block size $r = 4$, top-512 blocks (2,048 tokens) \\
Linear attention (49, GDN) & 8 Q/K ($d_k = 64$), 32 V ($d_v = 64$) \\
Positional encoding & Backbone NoPE (GDN \& QSA); indexer partial RoPE (64 dims, $\theta = 10^7$) \\
Normalization & GatedNorm (rank-16), no QK-Norm \\
Dense FFN & SwiGLU with softcap, $d_{\mathrm{ffn}} = 4800$ \\
MoE FFN & 192 routed (top-4) + 1 shared, $d_{\mathrm{moe\_ffn}} = 512$ \\
\bottomrule
\end{tabularx}
\end{table}

\subsection{Model Conversion Details}
\label{app:conversion}

\subsubsection{Model Dimension Expansion}
\label{app:dim-expansion}

YuLan-Mini uses a hidden dimension of $d = 1{,}920$ with 30 query heads and 6 key--value head groups ($d_h = 64$). Because 6 KV head groups cannot be partitioned evenly across power-of-two tensor- or head-parallel degrees, we widen the backbone to $d = 2{,}048$ with 32 query heads and 8 KV head groups ($d_h = 64$) prior to hybrid conversion while keeping the dense FFN width at 4,800. To preserve pretrained capabilities during this restructuring, we decouple the expansion into a function-preserving hidden-dimension step and a layer-wise distilled head-expansion step:

$\bullet$ \emph{Function-preserving width expansion ($1{,}920 \to 2{,}048$, keeping 30Q/6KV).} We zero-pad the added hidden channels in the input and output projections. Because zero-padding scales down the root-mean-square denominator of each activation vector by $\sqrt{1920/2048}$, amplifying the normalized output by its reciprocal, we rescale all RMSNorm gains by $\sqrt{1920/2048} \approx 0.9682$. This rescaling keeps initial KL divergence near zero (0.0013) and preserves teacher GSM8K accuracy.

$\bullet$ \emph{Attention-head expansion ($30\text{Q}/6\text{KV} \to 32\text{Q}/8\text{KV}$) and layer-wise distillation.} Changing the query-to-KV group ratio from 5 to 4 cannot be made lossless at initialization: duplicating two teacher KV groups with output-projection rescaling gives a structured starting point, but the remaining four groups each drop one query head, causing initial GSM8K accuracy to collapse to 0\%. Applying 10B-token end-to-end KL distillation directly to this widened student suffered from compounding cross-layer drift and recovered only about 60\% of teacher GSM8K accuracy. Instead, we froze the function-preserving 2,048-wide backbone as a teacher and distilled all 56 target 32Q/8KV attention layers (warm-started via KV-head duplication) and all 56 randomly initialized GDN layers independently with 10B-token per-layer output MSE matching. Before any end-to-end training, this objective recovered 32Q/8KV GSM8K accuracy from 0\% to 66.94\% and aligned both branches to the same frozen residual space for 7:1 hybrid assembly. In companion ablations, expanding KV groups to 32Q/8KV ($d_h = 64$) was also more stable than compressing to 32Q/4KV or doubling head dimension to 16Q/4KV ($d_h = 128$).

\subsubsection{Multi-Token Prediction (MTP)}
\label{app:mtp}

Multi-Token Prediction (MTP) is widely used in large-scale pre-training both as an auxiliary training objective and as a lightweight speculative drafter~\citep{gloeckle2024better,deepseekai2024deepseekv3}. Since our pipeline converts a pretrained backbone under a fixed compute budget, we examined whether jointly trained MTP---which backpropagates auxiliary gradients into the backbone---benefits architecture conversion and long-context continued pre-training. Although a lightweight single-step auxiliary head (prediction depth $D=1, \lambda=0.1$) remained active during 4K MoM upcycling and 32K continued pre-training, we ultimately omitted MTP ($D=0$) from 128K- and 512K-context continued pre-training, QSA conversion, and the released checkpoints.

To isolate the training trade-off, we swept the auxiliary loss weight $\lambda \in \{0.1, 0.2, 0.3\}$ at prediction depth $D=1$ on the 56-layer dense-FFN hybrid student ($d = 2{,}048$, prior to MoE upcycling) during 10B-token 4K-context KL distillation. As shown in Table~\ref{tab:app-mtp-ablation}, increasing $\lambda$ lowered MTP loss while monotonically raising primary LM loss, KL divergence, and LAMBADA~\citep{paperno_lambada_2016} perplexity, along with a 10.5\% step-time overhead. In subsequent pure-LM pre-training on the same student, disabling MTP ($D=0$) also outperformed retaining $D=1$ ($\lambda=0.3$) on GSM8K (72.48\% vs.\ 69.98\%, evaluated without speculative decoding).

Beyond training trade-offs, speculative verification on hybrid GDN layers requires staging and rolling back recurrent states and causal convolution buffers, which adds latency overhead at low concurrency in serving engines such as vLLM. Consistent with recent findings that decoupled, frozen-backbone drafters avoid interfering with the main language-modeling objective~\citep{li2025eagle3,zhao2026mtpd}, we therefore disabled MTP ($D=0$) across long-context training, QSA adaptation, and the released model.

\begin{table}[h]
\centering
\footnotesize
\setlength{\tabcolsep}{5.0pt}
\renewcommand{\arraystretch}{1.12}
\caption{Ablation of the MTP auxiliary loss weight ($\lambda$, depth $D=1$) on the 56-layer dense-FFN hybrid student during 10B-token 4K-context KL distillation. Higher auxiliary weight lowers MTP loss while degrading primary LM loss, KL divergence, and LAMBADA perplexity.}
\label{tab:app-mtp-ablation}
\begin{tabular}{@{}lccccc@{}}
\toprule
\textbf{Variant} & \textbf{LM Loss} & \textbf{KL Loss} & \textbf{MTP Aux Loss} & \textbf{LAMBADA PPL} & \textbf{Step Time} \\
\midrule
Baseline ($D=0$)      & \textbf{1.0072} & \textbf{0.0579} & --     & \textbf{19.49} & \textbf{28.2~s} \\
$D=1, \lambda=0.1$    & 1.0122          & 0.0642          & 0.9382 & 19.80          & 31.2~s (+10.5\%) \\
$D=1, \lambda=0.2$    & 1.0194          & 0.0697          & 0.8894 & 20.14          & 31.2~s (+10.5\%) \\
$D=1, \lambda=0.3$    & 1.0243          & 0.0743          & 0.8653 & 20.46          & 31.2~s (+10.5\%) \\
\bottomrule
\end{tabular}
\end{table}

\subsubsection{MoM Upcycling Configuration}
\label{app:mom-details}

During Mixture-of-Masks (MoM) upcycling~\citep{liu-proc-2025-Masks}, expert channel masks must reach target sparsity within the distillation window without destabilizing routing. In our 100B-token joint KL-distillation and MoM stage, we parameterize these masks with Hard-Concrete gates~\citep{louizos2018learning} using stretch bounds $a=-0.1, b = 1.1$ and initialize expert centers by cosine clustering of the pretrained FFN gate projections. To allow mask sparsity to converge faster than the backbone weights, we apply a $200\times$ learning-rate multiplier to the mask parameters relative to the backbone. Training combines KL distillation ($\alpha_{\mathrm{KL}} = 0.5$) and a square-root-gated softmax router with equal $0.1$ weights on the global load-balancing loss and the Lagrangian sparsity penalty targeting an active expert width of 512.

\subsection{Pre-training Details}
\label{app:pretraining}

\subsubsection{Training Hyperparameters and Parallelism}

Converting YuLan-Mini into YuLan-Hybrid spans eight training stages across architecture conversion, long-context continued pre-training, and QSA adaptation, summarized in Table~\ref{tab:app-stage-hparams}. Across all continued pre-training stages (32K, 128K, 512K, and Agent CPT), we hold the per-step batch capacity constant at 16.8M tokens and scale context parallelism as sequence length grows. For AdamH stabilization (Section~\ref{sec:pre-training-recipe}), the two-dimensional matrix-norm constraint applies to standard linear and embedding weights, while routed MoE experts, causal convolutions, routers, normalization gains, and scalar gates remain on standard AdamW~\citep{loshchilovDecoupledWeightDecay2019}. Because AdamH reuses AdamW's first- and second-moment buffers, optimizer states carry over across stage transitions without resetting.

\begin{table}[t]
\centering
\scriptsize
\setlength{\tabcolsep}{3.6pt}
\renewcommand{\arraystretch}{1.14}
\caption{Stage-wise training hyperparameters, context/expert parallelism (CP/EP; TP=1 and PP=1 across all GPU stages), and hardware across conversion, continued pre-training, and QSA adaptation. GBS and MBS denote global and micro batch sizes.}
\label{tab:app-stage-hparams}
\resizebox{\textwidth}{!}{%
\begin{tabular}{@{}lccccccc@{}}
\toprule
\textbf{Stage} & \textbf{Seq} & \textbf{Tokens} & \makecell{\textbf{GBS}\\\textbf{(MBS)}} & \textbf{LR Schedule} & \textbf{Optim.} & \textbf{CP / EP} & \textbf{Hardware} \\
\midrule
Layer-wise GDN/Attn Distill.  & 4K   & 10B / 10B & 1,024 (8) & $10^{-3}$ const. & AdamW & 1 / 1 & Hopper GPUs \\
MoM Upcycling + KL            & 4K   & 100B      & 1,024 (2) & $10^{-3}$ const. & AdamW & 1 / 1 & Hopper GPUs \\
CPT Stage 1 (32K)             & 32K  & 550B      & 512 (4)   & $5\times 10^{-4}$ const. & AdamW & 4 / 8 & Hopper GPUs \\
CPT Stage 2 (128K)            & 128K & 335B      & 128 (1)   & $5\times 10^{-4}$ const. & AdamH/W & 8 / 8 & 64$\times$ A800 \\
CPT Stage 3 (512K)            & 512K & 85B     & 32 (1)    & $5\times 10^{-4}$ const. & AdamH/W & 16 / 8 & 64$\times$ A800 \\
CPT Stage 4 (Agent 512K)      & 512K & 11.4B     & 32 (1)    & $5\times 10^{-4}$ const. & AdamH/W & 16 / 8 & 64$\times$ A800 \\
QSA Stage 1 (Warm-up)         & 512K & 1.0B / 1.0B\textsuperscript{*} & 32 (1) & $5\times 10^{-4}$ const. & AdamW & 8 / 8 & 32$\times$ A800 \\
QSA Stage 2 (Joint Sparse)    & 512K & 2.0B / 1.3B\textsuperscript{*} & 32 (1) & 5\% warm.\ $\to 10^{-5}$ const. & AdamW & 16 / 8 & 32$\times$ A800 \\
\bottomrule
\end{tabular}%
}

\vspace{3pt}
\parbox{\linewidth}{\footnotesize
\emph{Notes:} Regular continued pre-training totals 970B tokens across Stages 1--3 (981.4B including the 11.4B Agent CPT branch). Conversion stages at 4K context use RoPE (base 10K) on attention layers and NoPE on GDN; from 32K-context CPT onward, the entire backbone uses NoPE. Lightweight MTP ($D=1, \lambda=0.1$) is active in MoM and 32K CPT and disabled ($D=0$) from 128K-context CPT onward. \textsuperscript{*}QSA token budgets denote General / Agent branches prior to 70:30 weight merging.}
\end{table}

\subsubsection{Training Dynamics and Stability Ablations}

\begin{figure}[t]
    \centering
    \includegraphics[width=\linewidth]{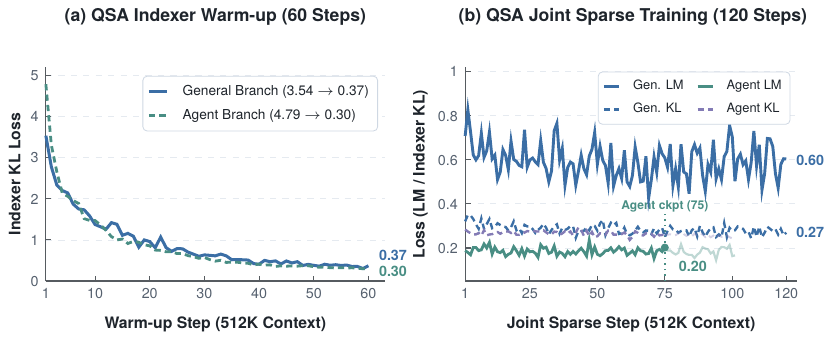}
    \caption{QSA sparse-attention conversion curves at 512K context length (32$\times$ A800 GPUs). (a)~Stage~1 indexer warm-up lowers indexer KL divergence from 3.54 to 0.37 on the General branch and from 4.79 to 0.30 on the Agent branch over 60 steps. (b)~Stage~2 joint sparse training lowers General LM loss (0.71 $\to$ 0.60) and indexer KL loss (0.32 $\to$ 0.27) over 120 steps; on the Agent branch, the selected step-75 checkpoint reaches LM loss 0.20 and indexer KL 0.26, with continuation beyond the selected checkpoint shown faded.}
    \label{fig:app-qsa-curves}
\end{figure}

Long-context hybrid pre-training and sparse-attention adaptation are sensitive to gradient spikes and routing drift. Figure~\ref{fig:app-qsa-curves} summarizes the QSA conversion dynamics, while the long-context stability results are discussed below.

\paragraph{Long-Context Training Dynamics and Stability} Across 431.7B tokens of 128K- and 512K-context continued pre-training, training remained numerically stable without divergence, with visible shifts at stage boundaries reflecting scheduled data-mixture updates. In controlled 100-step stability ablations at 128K context, GatedNorm, GatedAttn~\citep{qiu2025gatedattentionlargelanguage}, and logit soft-capping~\citep{gemma2_2024} each kept gradient norms below 1.0 with minimal change in LM loss ($<0.0003$). Over multi-thousand-step runs, occasional bounded spikes still appeared but recovered without causing divergence.

\paragraph{QSA Conversion Convergence} During sparse-attention adaptation at 512K context (Figure~\ref{fig:app-qsa-curves}), Stage~1 indexer warm-up aligned the sparse block scorer with dense attention on both branches within 60 steps. In Stage~2, joint sparse training converged steadily while keeping the global MoE load-balancing loss near 1.0. On the narrower Agent branch, selecting the step-75 checkpoint balanced convergence against overfitting prior to 70:30 weight merging with the General branch.

\subsubsection{Optimizer Exploration (Muon)}

Before committing to AdamW and Hybrid AdamH for full-scale continued pre-training, we ran 2B-token pilot probes on the early dense-FFN hybrid student ($d=1{,}920$, prior to MoE upcycling) to compare standard and oblique-manifold Muon variants~\citep{jordan2024muon,liu2025muon} against AdamW. At a matched $2\times 10^{-4}$ learning rate, Muon showed minor gains on retrieval and reasoning subsets but slightly trailed AdamW on mathematics, general knowledge, and code benchmarks. It was also more sensitive to higher learning rates ($4\times 10^{-4}$), constant learning-rate schedules without annealing, and FP8 training. We therefore did not adopt Muon for full-scale runs, retaining AdamW and transitioning to Hybrid AdamH/AdamW at 128K-context CPT.

\subsection{Data}

Table~\ref{tab:open_sft_datasets} lists representative open-source chain-of-thought and agentic corpora used in post-training.

\begin{table*}[h]
\centering
\footnotesize
\caption{Representative open-source chain-of-thought datasets.}
\label{tab:open_sft_datasets}

\begin{tabularx}{\textwidth}{@{}p{1.8cm}X@{}}
\toprule
\textbf{Category} & \textbf{Dataset} \\
\midrule

Math &
OpenMathInstruct-2~\citep{openmathinstruct2} \\

&
Nemotron-Math-v2~\citep{nemotron_math_v2} \\

&
Light-R1-SFTData~\citep{light_r1_sftdata} \\

&
Numina-CoT~\citep{numina_cot} \\

&
Ring-lite-sft-data~\citep{ring_lite_sft} \\

\midrule

Coding &
OpenThought3-1.2M~\citep{openthoughts3} \\

&
rStar-Coder~\citep{rstar_coder} \\

&
KodCode-V1-SFT-R1~\citep{kodcode_v1} \\

&
Ling-Coder-SFT~\citep{ling_coder_sft} \\

&
X-Coder-SFT-376k~\citep{x_coder_sft} \\

&
Ring-lite-sft-data~\citep{ring_lite_sft} \\

\midrule

STEM &
Nemotron-Post-Training-Dataset-v1~\citep{nemotron_post_training_v1} \\

&
Ring-lite-sft-data~\citep{ring_lite_sft} \\

\midrule

SWE &
R2EGym-SFT-Trajectories~\citep{r2egym_sft} \\

\midrule

Agent &
Toucan~\citep{toucan_1_5m} \\

&
Nemotron-Math-v2-Agent~\citep{nemotron_math_v2} \\

&
OpenThoughts-Agent-v1-SFT~\citep{openthoughts_agent_v1} \\

&
Nemotron-Post-Training-Dataset-v1 (Tool)~\citep{nemotron_post_training_v1} \\

\midrule

General &
OpenHermes-2.5~\citep{openhermes_2_5} \\

&
Nemotron-Post-Training-Dataset-v2~\citep{nemotron_post_training_v2} \\

&
Magpie-Pro-300K-Filtered~\citep{magpie_pro_300k} \\

&
UltraChat-200K~\citep{ultrachat_200k} \\

&
SYNTHETIC-1~\citep{synthetic_1} \\

\bottomrule
\end{tabularx}
\end{table*}

\subsection{Data Experiments}  %

\subsubsection{Repository-Level Code Data}
\label{sec:repo-data}
\paragraph{Comparison with file-level code pretraining.}
We further compare our repository-level corpus with SwallowCode~\citep{fujii2025swallowcode}, a strong high-quality code pretraining corpus, using exactly the same model and continued-pretraining budget. As shown in Table~\ref{tab:repo_vs_swallow}, training on our repository-level data achieves a higher overall code benchmark score than SwallowCode (20.77 vs.\ 19.57). More importantly, the advantage becomes substantially larger when evaluating long-context understanding. Unlike simply packing unrelated source files into long sequences, our repository-level format places files with genuine structural and semantic dependencies in the same context. We hypothesize that these naturally occurring long-range dependencies provide a more suitable training signal for learning to reason over large software projects.

\begin{table}[h]
\centering
\small
\caption{Comparison between repository-level code data and SwallowCode under the same continued-pretraining budget. Code AVG is averaged over EvalPlus, MultiPL-E, and CRUXEval.}
\label{tab:repo_vs_swallow}
\begin{tabular}{lccccc}
\toprule
\textbf{Training Data} &
\textbf{Code AVG} &
\textbf{RULER-4K} &
\textbf{RULER-8K} &
\textbf{RULER-16K} &
\textbf{RULER-32K} \\
\midrule

SwallowCode
& 19.57
& 80.11
& 71.05
& 68.36
& 56.48 \\

Our Repository-level Code
& \textbf{20.77}
& \textbf{83.73}
& \textbf{76.97}
& \textbf{73.28}
& \textbf{63.85} \\
\bottomrule
\end{tabular}
\end{table}

\paragraph{Effect of repository-aware data representations.}
We also ablate the semantic information attached to repository-level code. As shown in Table~\ref{tab:repo_format_ablation}, these results suggest that the two signals provide complementary information: LSP annotations expose fine-grained program semantics such as symbols, signatures, definitions, and call relations, whereas repository summaries provide higher-level descriptions of project functionality and organization.

\begin{table}[h]
\centering
\small
\caption{Ablation of repository-aware code representations under the same 10B-token continued-pretraining budget. AVG is averaged over EvalPlus, MultiPL-E, and CRUXEval.}
\label{tab:repo_format_ablation}
\begin{tabular}{lc}
\toprule
\textbf{Training Setting} & \textbf{AVG} \\
\midrule
w/ LSP              & 20.13 \\
w/ Summary          & 20.35 \\
w/ LSP+Summary      & \textbf{20.77} \\
\bottomrule
\end{tabular}
\end{table}

\subsection{Data Infrastructure}

\subsubsection{Parallel Tokenizer}
\label{app:parallel-tokenizer}

\begin{figure}[t]
    \centering
    \includegraphics[width=0.92\linewidth]{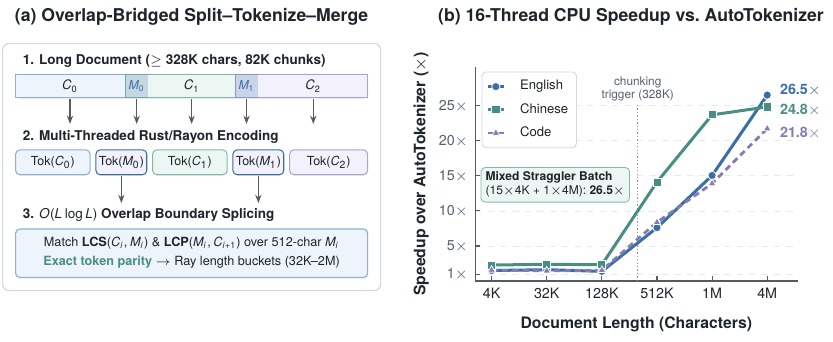}
    \caption{Parallel tokenizer design and 16-thread CPU benchmark on the 99K-vocabulary YuLan-Hybrid tokenizer (averaged over five runs on an Intel Xeon Platinum 8358). (a)~Overlap-bridged split--tokenize--merge pipeline. (b)~Single-document speedup over Hugging Face AutoTokenizer across English, Chinese, and code from 4K to 4M characters, reaching $21.8\times$--$26.5\times$ at 4M characters and $26.5\times$ on a mixed straggler batch.}
    \label{fig:app-tokenizer}
\end{figure}

Preparing 512K-context pre-training corpora exposes a straggler bottleneck in standard batch tokenization: because Hugging Face's Rust tokenizers parallelize across documents rather than within a single document, one long repository or book can stall all remaining CPU cores until it finishes sequentially. Adapting the split--tokenize--merge design of OpenLMLab ParallelTokenizer~\citep{openlmlab2024paralleltokenizer}, we built a distributed Rust and Ray~\citep{moritz2018ray} tokenization pipeline to parallelize within ultra-long documents without boundary discrepancies:

$\bullet$ \emph{Overlap-bridged parallel tokenization.} Splitting text naively at arbitrary character offsets can break BPE merges across chunk cuts. To prevent boundary artifacts while encoding chunks in parallel, our multi-threaded Rust/Rayon extension triggers on documents exceeding roughly 328K characters, partitioning them into 82K-character chunks interleaved with 512-character overlap bridges $[C_0, M_0, C_1, M_1, \ldots, C_k]$ (Figure~\ref{fig:app-tokenizer}a). Whereas the upstream Python implementation encodes one string at a time and aligns seams via quadratic-time sequence matching, we encode all chunks concurrently in Rust and resolve exact splice indices via binary-search longest common suffix ($\text{LCS}(C_i, M_i)$) and longest common prefix ($\text{LCP}(M_i, C_{i+1})$) in $O(L \log L)$ time. Shorter documents bypass chunking automatically.

$\bullet$ \emph{Cluster-level Ray sharding and length bucketing.} At the cluster level, Ray partitions large input files into parallel shards and routes tokenized sequences into length buckets (32K, 128K, 512K, and 2M tokens) prior to packing into binary training shards.

Figure~\ref{fig:app-tokenizer}b summarizes our 16-thread CPU benchmark on the YuLan-Hybrid tokenizer. Across all tested English, Chinese, code, and multi-script Unicode workloads---as well as a mixed straggler batch ($15\times 4\text{K} + 1\times 4\text{M}$ characters)---the chunked path matched Hugging Face AutoTokenizer with exact token-ID parity. Below the $\approx$328K-character threshold, bypassing chunking adds negligible overhead relative to non-chunked Rust; at 512K--4M characters, chunked encoding achieves $7.6\times$--$26.5\times$ speedups over AutoTokenizer and reduces mixed straggler batch latency from 3.1~s to 117~ms ($26.5\times$ faster than AutoTokenizer and $20.2\times$ faster than non-chunked Rust).

\subsection{Evaluation Details}
\label{app:evaluation}

\subsubsection{Evaluation Protocols and Decoding Settings}

Base-model evaluations across general knowledge, reasoning, and long-context tasks are conducted via OpenCompass~\citep{2023opencompass} using standardized prompt templates, and the EvalPlus, MultiPL-E, and CRUXEval execution harnesses for code benchmarks. For post-trained reasoning and agentic benchmarks (MATH-500, AIME 2024/2025, LiveCodeBench, SWE-bench Verified, GAIA-Search, BFCL~v4, $\tau^2$-Bench, Terminal-Bench 2.1, IFBench), we enable chain-of-thought reasoning with our thinking-mode template at temperature $T = 0.6$ and nucleus sampling $p = 0.95$, using multi-sample averaging where standard (e.g., avg@8 for AIME 2024/2025).

\subsubsection{Long-Context Serving Benchmarks}
\label{app:serving-bench}

Tables~\ref{tab:app-serving-tp4} and~\ref{tab:app-serving-tp2} report the complete NVIDIA A800 latency and throughput measurements underlying Figure~\ref{fig:hero}b and the 512K-token A800 entries of Table~\ref{tab:qsa-speed}, comparing YuLan-Hybrid (49 GDN + 7 QSA) against Qwen3-30B-A3B-Instruct-2507, a 56-layer full-GQA YuLan-MoE baseline, and the pre-QSA hybrid checkpoint (49 GDN + 7 GQA).

All measurements use fixed-length synthetic prompts with prefix caching disabled, greedy decoding, and ignored end-of-sequence tokens to fix output length at 256 tokens per request, averaged over three runs after warmup. To compare all models under an identical workload without KV-cache preemption on the full-attention baselines, we match concurrency per context length (8 for 4K--128K, 4 for 256K, and 2 for 512K inputs; $\approx$1M concurrent prompt tokens from 128K onward) and list each model's 512K-context KV-cache capacity in Table~\ref{tab:app-serving-tp4}. Alongside prefill throughput and time to first token (TTFT), we report \emph{Serving TPOT} (mean time per output token across simultaneously arriving requests under chunked prefill) and \emph{Pure-Decode TPOT} (TPOT of the final request after all prefills finish, isolating decoding latency without chunked-prefill interference). From 4K to 512K tokens, YuLan-Hybrid keeps pure-decode latency nearly flat at 8.7--10.7~ms, whereas both full-attention baselines more than double to roughly 22~ms at 128K--512K tokens.

\begin{table}[t]
\centering
\scriptsize
\setlength{\tabcolsep}{2.5pt}
\renewcommand{\arraystretch}{1.12}
\caption{Full 4$\times$ NVIDIA A800 (TP~4, BF16) serving benchmark measurements (mean $\pm$ std over 3 runs). YuLan-Hybrid (49 GDN + 7 QSA), Qwen3-30B-A3B (512K via YaRN~\citep{peng2024yarn}), and 56L Full-GQA (randomly initialized weights) run on vLLM~0.30.0; Pre-QSA Hybrid (49 GDN + 7 GQA) runs on vLLM~0.18.1. KV-cache capacity at 512K (in requests): 27.3 for YuLan-Hybrid, 31.0 for Pre-QSA Hybrid, 4.7 for Qwen3-30B-A3B, and 3.9 for 56L Full-GQA.}
\label{tab:app-serving-tp4}
\resizebox{\textwidth}{!}{%
\begin{tabular}{@{}llrrrrrr@{}}
\toprule
\makecell[l]{\textbf{Context}\\\textbf{(Conc.)}} & \textbf{Model} & \makecell{\textbf{Prefill}\\\textbf{(tok/s)}} & \makecell{\textbf{TTFT}\\\textbf{(ms)}} & \makecell{\textbf{Serv.\ TPOT}\\\textbf{(ms)}} & \makecell{\textbf{Pure Dec.}\\\textbf{(ms)}} & \makecell{\textbf{E2E Total}\\\textbf{(tok/s)}} & \makecell{\textbf{E2E}\\\textbf{Speedup}} \\
\midrule
4K (8)   & YuLan-Hybrid    & 34,605 $\pm$ 325 & 667 $\pm$ 10 & 11.81 $\pm$ 0.19 & 10.68 $\pm$ 0.19 & 9,424 $\pm$ 141 & 1.00$\times$ \\
         & Qwen3-30B-A3B   & 40,745 $\pm$ 147 & 560 $\pm$ 2 & 9.33 $\pm$ 0.34 & 8.39 $\pm$ 0.34 & 11,797 $\pm$ 338 & 0.80$\times$ \\
         & 56L Full-GQA    & 48,150 $\pm$ 47 & 469 $\pm$ 10 & 9.75 $\pm$ 0.03 & 8.97 $\pm$ 0.01 & 11,716 $\pm$ 50 & 0.80$\times$ \\
         & Pre-QSA Hybrid  & 36,078 $\pm$ 66 & 649 $\pm$ 4 & 11.55 $\pm$ 0.20 & 10.41 $\pm$ 0.21 & 9,634 $\pm$ 149 & 0.98$\times$ \\
\midrule
32K (8)  & YuLan-Hybrid    & 34,745 $\pm$ 55 & 4,522 $\pm$ 3 & 22.84 $\pm$ 0.11 & 10.49 $\pm$ 0.10 & 25,197 $\pm$ 78 & 1.00$\times$ \\
         & Qwen3-30B-A3B   & 25,515 $\pm$ 52 & 6,271 $\pm$ 6 & 29.41 $\pm$ 0.04 & 11.47 $\pm$ 0.01 & 19,000 $\pm$ 21 & 1.33$\times$ \\
         & 56L Full-GQA    & 33,478 $\pm$ 77 & 4,714 $\pm$ 2 & 25.66 $\pm$ 0.07 & 12.50 $\pm$ 0.06 & 23,168 $\pm$ 35 & 1.09$\times$ \\
         & Pre-QSA Hybrid  & 36,786 $\pm$ 35 & 4,256 $\pm$ 12 & 21.89 $\pm$ 0.10 & 10.34 $\pm$ 0.09 & 26,498 $\pm$ 98 & 0.95$\times$ \\
\midrule
128K (8) & YuLan-Hybrid    & 31,337 $\pm$ 17 & 19,506 $\pm$ 29 & 66.76 $\pm$ 0.02 & 10.68 $\pm$ 0.04 & 28,318 $\pm$ 27 & 1.00$\times$ \\
         & Qwen3-30B-A3B   & 10,591 $\pm$ 14 & 61,201 $\pm$ 57 & 212.03 $\pm$ 0.37 & 20.56 $\pm$ 0.05 & 9,051 $\pm$ 12 & \textbf{3.13$\times$} \\
         & 56L Full-GQA    & 15,796 $\pm$ 17 & 40,858 $\pm$ 16 & 147.22 $\pm$ 0.04 & 22.05 $\pm$ 0.02 & 13,253 $\pm$ 1 & \textbf{2.14$\times$} \\
         & Pre-QSA Hybrid  & 31,937 $\pm$ 34 & 19,140 $\pm$ 17 & 66.43 $\pm$ 0.04 & 11.06 $\pm$ 0.07 & 28,673 $\pm$ 17 & 0.99$\times$ \\
\midrule
256K (4) & YuLan-Hybrid    & 27,581 $\pm$ 6 & 24,680 $\pm$ 38 & 65.85 $\pm$ 0.43 & 9.92 $\pm$ 0.39 & 25,024 $\pm$ 66 & 1.00$\times$ \\
         & Qwen3-30B-A3B   & 5,953 $\pm$ 2 & 117,637 $\pm$ 19 & 309.15 $\pm$ 0.14 & 20.73 $\pm$ 0.12 & 5,312 $\pm$ 1 & \textbf{4.71$\times$} \\
         & 56L Full-GQA    & 9,149 $\pm$ 8 & 76,773 $\pm$ 52 & 207.01 $\pm$ 0.14 & 21.84 $\pm$ 0.21 & 8,054 $\pm$ 4 & \textbf{3.11$\times$} \\
         & Pre-QSA Hybrid  & 26,870 $\pm$ 34 & 25,298 $\pm$ 53 & 67.33 $\pm$ 0.13 & 9.98 $\pm$ 0.01 & 24,453 $\pm$ 13 & 1.02$\times$ \\
\midrule
512K (2) & YuLan-Hybrid    & 20,968 $\pm$ 8 & 38,661 $\pm$ 76 & 59.85 $\pm$ 0.05 & 8.73 $\pm$ 0.04 & 19,327 $\pm$ 29 & 1.00$\times$ \\
         & Qwen3-30B-A3B   & 3,156 $\pm$ 0.4 & 258,507 $\pm$ 66 & 381.99 $\pm$ 0.56 & 21.57 $\pm$ 0.80 & 2,940 $\pm$ 2 & \textbf{6.57$\times$} \\
         & 56L Full-GQA    & 4,972 $\pm$ 7 & 163,970 $\pm$ 51 & 249.39 $\pm$ 0.11 & 21.85 $\pm$ 0.03 & 4,595 $\pm$ 1 & \textbf{4.21$\times$} \\
         & Pre-QSA Hybrid  & 20,362 $\pm$ 37 & 39,347 $\pm$ 54 & 60.23 $\pm$ 0.05 & 9.00 $\pm$ 0.06 & 19,058 $\pm$ 23 & 1.01$\times$ \\
\bottomrule
\end{tabular}%
}

\vspace{3pt}
\parbox{\linewidth}{\footnotesize
\emph{Note:} E2E Speedup reports YuLan-Hybrid end-to-end total throughput divided by each baseline at the same context length and concurrency.}
\end{table}

\begin{table}[t]
\centering
\footnotesize
\setlength{\tabcolsep}{3.2pt}
\renewcommand{\arraystretch}{1.12}
\caption{Two-GPU NVIDIA A800 (TP~2, BF16) serving comparison at 512K input tokens and concurrency 2, comparing YuLan-Hybrid (49 GDN + 7 QSA, vLLM~0.30.0) against Pre-QSA Hybrid (49 GDN + 7 GQA, vLLM~0.18.1), corresponding to the 512K-token A800 entries in Table~\ref{tab:qsa-speed}.}
\label{tab:app-serving-tp2}
\begin{tabular}{@{}lrrrrr@{}}
\toprule
\textbf{Model (A800 TP~2, 512K)} & \makecell{\textbf{Prefill}\\\textbf{(tok/s)}} & \makecell{\textbf{TTFT}\\\textbf{(ms)}} & \makecell{\textbf{Serv.\ TPOT}\\\textbf{(ms)}} & \makecell{\textbf{Pure Dec.}\\\textbf{(ms)}} & \makecell{\textbf{E2E Total}\\\textbf{(tok/s)}} \\
\midrule
Pre-QSA (49 GDN + 7 GQA)      & 13,233 $\pm$ 21 & 60,820 $\pm$ 15 & 92.02 $\pm$ 0.14 & 11.53 $\pm$ 0.25 & 12,385 $\pm$ 7 \\
YuLan-Hybrid (49 GDN + 7 QSA) & \textbf{17,761 $\pm$ 9} & \textbf{45,453 $\pm$ 73} & \textbf{69.30 $\pm$ 0.07} & \textbf{9.31 $\pm$ 0.08} & \textbf{16,517 $\pm$ 14} \\
\midrule
\textbf{Speedup (QSA / GQA)}  & \textbf{1.34$\times$} & \textbf{1.34$\times$} & \textbf{1.33$\times$} & \textbf{1.24$\times$} & \textbf{1.33$\times$} \\
\bottomrule
\end{tabular}
\end{table}

\subsubsection{Detailed RULER Breakdown}
\label{app:ruler-breakdown}

Converting the remaining seven full-attention layers to QSA affects long-context retrieval tasks unevenly. Table~\ref{tab:app-ruler-per-task} breaks down all 13 RULER subtasks from 4K to 128K tokens under the same OpenCompass harness, comparing the pre-QSA 512K-context checkpoint (YuLan-Hybrid-GQA-Base) with the final merged QSA base checkpoint (YuLan-Hybrid-QSA-Base). Across 4K--128K tokens, the final QSA checkpoint improves the overall mean from 77.56\% to 78.85\% (and from 62.20\% to 62.75\% at 128K tokens), with gains on multi-hop variable tracking, document QA, aggregation, and multi-query/multi-value retrieval (reflecting both QSA adaptation and 70:30 weight merging of the General and Agent branches). The primary regression occurs on NIAH-MultiKey-2 at 64K--128K tokens (61.4 $\to$ 30.0 and 37.4 $\to$ 15.8), where retrieving a target needle amid dense distractors is more sensitive to top-$k$ block selection.

\begin{table}[t]
\centering
\scriptsize
\setlength{\tabcolsep}{2.4pt}
\renewcommand{\arraystretch}{1.10}
\caption{Per-task RULER accuracy (\%) across 4K--128K input lengths comparing YuLan-Hybrid-GQA-Base (pre-QSA 512K-context checkpoint) and final YuLan-Hybrid-QSA-Base (70:30 merged QSA) under the same OpenCompass evaluation harness.}
\label{tab:app-ruler-per-task}
\resizebox{\textwidth}{!}{%
\begin{tabular}{@{}lrrrrrrr|rrrrrrr@{}}
\toprule
& \multicolumn{7}{c|}{\textbf{YuLan-Hybrid-GQA-Base (Pre-QSA)}} & \multicolumn{7}{c}{\textbf{YuLan-Hybrid-QSA-Base (Final)}} \\
\cmidrule(lr){2-8} \cmidrule(lr){9-15}
\textbf{RULER Subtask} & \textbf{4K} & \textbf{8K} & \textbf{16K} & \textbf{32K} & \textbf{64K} & \textbf{128K} & \textbf{Avg} & \textbf{4K} & \textbf{8K} & \textbf{16K} & \textbf{32K} & \textbf{64K} & \textbf{128K} & \textbf{Avg} \\
\midrule
NIAH-Single-1   & 100.0 & 100.0 & 100.0 & 100.0 & 100.0 & 100.0 & 100.0 & 100.0 & 100.0 & 100.0 & 100.0 & 100.0 & 99.8 & 100.0 \\
NIAH-Single-2   & 100.0 & 100.0 & 100.0 & 100.0 & 98.4 & 95.4 & 99.0 & 100.0 & 100.0 & 100.0 & 100.0 & 99.8 & 91.4 & 98.5 \\
NIAH-Single-3   & 100.0 & 100.0 & 100.0 & 100.0 & 99.0 & 97.2 & 99.4 & 99.6 & 100.0 & 100.0 & 99.6 & 99.2 & 98.4 & 99.5 \\
NIAH-MultiKey-1 & 99.0 & 95.2 & 91.4 & 90.8 & 85.0 & 69.6 & 88.5 & 99.0 & 95.2 & 92.8 & 94.2 & 80.4 & 60.8 & 87.1 \\
NIAH-MultiKey-2 & 96.0 & 90.2 & 84.2 & 68.8 & 61.4 & 37.4 & 73.0 & 97.8 & 95.6 & 84.8 & 56.4 & 30.0 & 15.8 & 63.4 \\
NIAH-MultiKey-3 & 99.4 & 95.0 & 72.8 & 62.0 & 27.4 & 15.8 & 62.1 & 98.2 & 90.2 & 76.8 & 58.6 & 49.4 & 12.4 & 64.3 \\
NIAH-MultiValue & 95.5 & 96.2 & 93.7 & 88.9 & 69.3 & 44.5 & 81.3 & 95.1 & 97.6 & 95.5 & 92.0 & 66.9 & 56.1 & 83.8 \\
NIAH-MultiQuery & 99.7 & 98.7 & 98.1 & 94.6 & 88.9 & 78.4 & 93.0 & 99.7 & 99.6 & 98.9 & 97.0 & 89.8 & 86.8 & 95.3 \\
VT              & 41.2 & 38.9 & 37.4 & 31.9 & 28.4 & 27.8 & 34.3 & 53.8 & 43.0 & 37.6 & 37.2 & 36.2 & 38.1 & 41.0 \\
FWE             & 93.9 & 83.6 & 91.5 & 80.3 & 87.0 & 87.3 & 87.3 & 96.9 & 88.3 & 94.6 & 79.7 & 89.3 & 92.5 & 90.2 \\
CWE             & 93.9 & 95.6 & 97.3 & 96.9 & 95.3 & 92.3 & 95.2 & 97.9 & 98.3 & 98.6 & 98.2 & 96.3 & 93.6 & 97.2 \\
QA-SQuAD        & 65.8 & 63.6 & 53.6 & 60.4 & 43.0 & 32.8 & 53.2 & 73.4 & 69.8 & 63.2 & 65.2 & 45.8 & 36.6 & 59.0 \\
QA-HotpotQA     & 51.0 & 45.6 & 44.6 & 41.6 & 39.4 & 30.0 & 42.0 & 52.2 & 48.8 & 51.2 & 47.2 & 42.2 & 33.6 & 45.9 \\
\midrule
\textbf{Overall Mean}      & \textbf{87.34} & \textbf{84.82} & \textbf{81.89} & \textbf{78.16} & \textbf{70.96} & \textbf{62.20} & \textbf{77.56} & \textbf{89.51} & \textbf{86.65} & \textbf{84.15} & \textbf{78.87} & \textbf{71.17} & \textbf{62.75} & \textbf{78.85} \\
\bottomrule
\end{tabular}%
}
\end{table}

\clearpage
\subsubsection{Post-Training Model Merging}

Table~\ref{tab:app-model-merging} compares three post-training weight-merging profiles across mathematical reasoning, code generation, instruction following, and agentic benchmarks; the Base-Anchored configuration achieves the highest overall mean (56.33\%) and is selected for the final release.

\begin{table}[h]
\centering
\small
\caption{Evaluation of different model merging configurations (all scores in \%). Bold indicates the best result in each row. SWE-bench Verified and GAIA are evaluated on subsets of 80 and 50 instances, respectively, for consistent comparison. Base-Anchored is selected as the final configuration.}
\label{tab:app-model-merging}
\begin{tabular}{lccc}
\toprule
\textbf{Benchmark} & \textbf{Expert-Heavy} & \textbf{Balanced} & \textbf{Base-Anchored} \\
\midrule
\multicolumn{4}{l}{\textbf{Mathematical Reasoning}} \\
\quad MATH-500              & \textbf{94.40} & \textbf{94.40} & 94.20          \\
\quad AIME 2024 (avg@8)     & 66.67          & 69.58          & \textbf{71.67} \\
\quad AIME 2025 (avg@8)     & \textbf{67.08} & 66.25          & 65.83          \\
\midrule
\multicolumn{4}{l}{\textbf{Code Generation}} \\
\quad BigCodeBench (Full)   & 41.93          & \textbf{42.89} & 41.84          \\
\quad BigCodeBench (Hard)   & 18.24          & \textbf{26.35} & 22.97          \\
\quad LiveCodeBench         & 61.71          & 65.14          & \textbf{66.86} \\
\midrule
\multicolumn{4}{l}{\textbf{Instruction Following}} \\
\quad IFBench               & 47.00          & 49.00          & \textbf{51.00} \\
\quad IFEval                & 80.22          & \textbf{81.15} & 80.59          \\
\midrule
\multicolumn{4}{l}{\textbf{Tool Use and Agentic Capabilities}} \\
\quad BFCL v4               & \textbf{54.29} & 53.70          & 53.48          \\
\quad Pinchbench            & 54.36          & 53.45          & \textbf{56.87} \\
\quad Terminal-Bench 2.1    & 8.99           & 7.87           & \textbf{11.24} \\
\quad SWE-bench Verified    & 38.75          & 38.75          & \textbf{43.75} \\
\quad GAIA                  & 60.00          & 66.00          & \textbf{68.00} \\
\quad $\tau^2$-Bench        & 56.00          & 56.00          & \textbf{60.27} \\
\midrule
\textbf{Mean}               & 53.55          & 55.04          & \textbf{56.33} \\
\bottomrule
\end{tabular}
\end{table}

\end{document}